\RequirePackage{fix-cm}
\documentclass[10pt,twocolumn,letterpaper]{article}

\usepackage[pagenumbers]{cvpr}

\usepackage{iftex}
\ifXeTeX
  \usepackage{fontspec}
\fi
\usepackage{microtype}
\usepackage{url}

\renewcommand{\paragraph}[1]{\vspace{1.25mm}\noindent\textbf{#1}}

\usepackage{array}
\usepackage{multirow}
\usepackage{tikz}
\usetikzlibrary{arrows,positioning,calc,fit,backgrounds,shapes.misc,shapes.geometric,arrows.meta}

\definecolor{oursC}{HTML}{2E6FB7}
\definecolor{priorC}{HTML}{B5523B}
\definecolor{stopC}{HTML}{D98E04}
\definecolor{softG}{HTML}{F2F2F2}
\definecolor{lineG}{HTML}{8C8C8C}

\newcommand{\best}[1]{\textbf{#1}}
\newcommand{\second}[1]{\underline{#1}}
\newcommand{\cmark}{{\color{oursC}\ensuremath{\checkmark}}}
\newcommand{\xmark}{{\color{priorC}\ensuremath{\times}}}

\definecolor{orFill}{HTML}{FBE5D6}\definecolor{orLine}{HTML}{F4B183}\definecolor{orText}{HTML}{C55A11}
\definecolor{grFill}{HTML}{E2F0D9}\definecolor{grLine}{HTML}{A9D18E}\definecolor{grText}{HTML}{548235}
\definecolor{yeFill}{HTML}{FFF2CC}\definecolor{yeLine}{HTML}{FFD966}\definecolor{yeText}{HTML}{BF9000}
\definecolor{blFill}{HTML}{DAE3F3}\definecolor{blLine}{HTML}{8FAADC}\definecolor{blText}{HTML}{2F5597}
\definecolor{gyFill}{HTML}{EDEDED}\definecolor{gyLine}{HTML}{BFBFBF}\definecolor{gyText}{HTML}{595959}

\newcommand{\STOP}{\textup{\textsc{Stop}}\xspace}
\newcommand{\ours}{RestoreJev\xspace}
\DeclareMathOperator*{\argmax}{arg\,max}

\newcommand{\score}{S}
\newcommand{\val}{U}
\newcommand{\gain}{G}

\definecolor{cvprblue}{rgb}{0.21,0.49,0.74}
\usepackage[pagebackref=false,breaklinks=true,colorlinks,allcolors=cvprblue]{hyperref}

\def\confName{CVPR}
\def\confYear{2027}

\title{RestoreJev: Learning Agentic Image Restoration with System One Decisions}

\author{Song Fei$^{1}$ \quad Tian Ye$^{1}$ \quad Sicheng Yang$^{1}$ \quad Wenxue Li$^{1}$ \quad Lei Zhu$^{1,2*}$\\[4pt]
$^{1}$The Hong Kong University of Science and Technology (Guangzhou)\\
$^{2}$The Hong Kong University of Science and Technology\\[2pt]
{\tt\small sfei285@connect.hkust-gz.edu.cn, leizhu@hkust-gz.edu.cn}\\
{\small $^{*}$Corresponding author}
}

\begin{document}
\maketitle
\begin{abstract}
Real-world photographs often exhibit interacting degradations, making restoration quality sensitive to the order of operations.
For many restoration agents, planning with language or vision-language models and testing candidate tools introduce substantial inference latency.
We introduce \textbf{\ours}, which reformulates agentic image restoration as sequential decision making under Jev's System One paradigm.
Given the current image and goal, \ours predicts a probability distribution over 23 tools spanning eight degradation types and the option to stop in one forward pass.
A tool's contribution to the final image depends on subsequent operations and the restoration goal.
We therefore derive goal-conditioned supervision from offline trajectories evaluated for fidelity, perceptual quality, and a balance of both.
At each state, we value each tool by the highest-scoring trajectory that applies it next.
The resulting targets favor stopping when further gains are marginal.
Across all three MiO100 degradation groups, \ours achieves the lowest LPIPS in balanced mode and the highest scores on all three no-reference metrics in perceptual mode among all compared methods.
With models preloaded, balanced \ours delivers end-to-end speedups of about $60\times$ over 4KAgent and $15\times$ over AgenticIR.
Project page: {\upshape\urlstyle{sf}\url{https://w2genai-lab.github.io/RestoreJev/}}
\end{abstract}

\section{Introduction}
\label{sec:intro}

Image restoration aims to remove noise, blur, haze, and other degradations while preserving scene structure and fine detail.
Interacting degradations make the reconstruction sensitive to the order of operations.
In a noisy, hazy image, dehazing can amplify noise and make it harder for a subsequent denoiser to preserve fine textures (\cref{fig:motivation}a).
Even with known degradations, restoration requires an appropriate sequence of operations and a stopping criterion to prevent overprocessing.

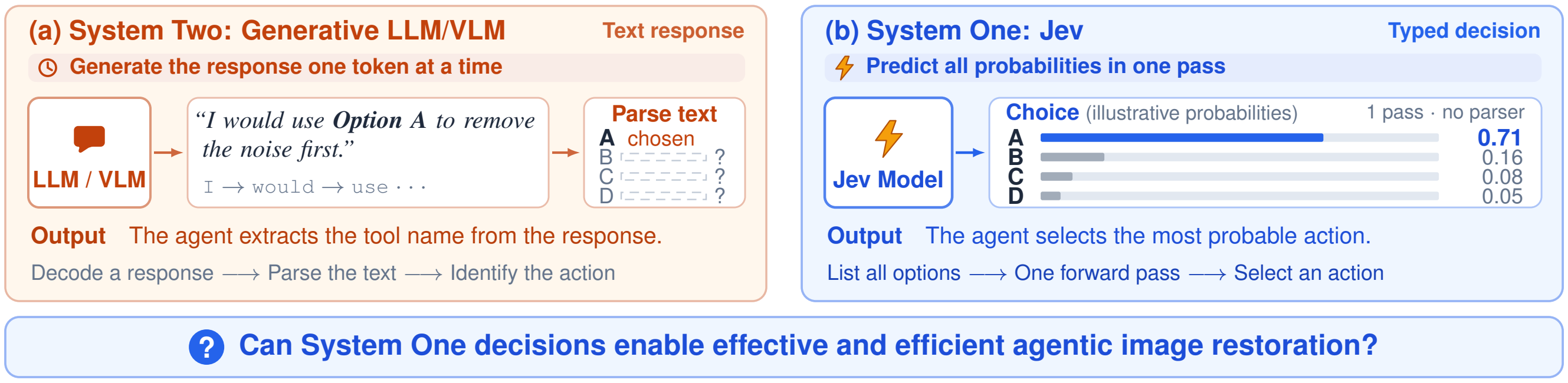
\begin{figure*}[t]
\centering
\resizebox{\textwidth}{!}{%
\begingroup
\definecolor{jvInk}{HTML}{1E293B}%
\definecolor{jvMuted}{HTML}{64748B}%
\definecolor{jvLine}{HTML}{CBD5E1}%
\definecolor{jvBlue}{HTML}{2563EB}%
\definecolor{jvBlueD}{HTML}{1D4ED8}%
\definecolor{jvBlueBg}{HTML}{EFF6FF}%
\definecolor{jvWarm}{HTML}{C2410C}%
\definecolor{jvWarmBg}{HTML}{FFF7ED}%
\definecolor{jvGold}{HTML}{F59E0B}%
\definecolor{jvGoldD}{HTML}{B45309}%
\definecolor{jvTrack}{HTML}{E2E8F0}%
\begin{tikzpicture}[
  x=1cm,y=1cm,font=\sffamily\fontsize{8.4}{9.8}\selectfont,
  text=jvInk, >={Latex[length=1.45mm,width=1.08mm]},
  every node/.style={inner sep=0pt},
  pics/jvclock/.style={code={
    \draw[pic actions,line width=.7pt] (0,0) circle (.13);
    \draw[pic actions,line width=.7pt,line cap=round] (0,.08)--(0,0)--(.065,-.038);
  }},
  pics/jvbolt/.style={code={
    \path[fill=jvGold,draw=jvGoldD,line width=.42pt,line join=round]
      (.014,.18)--(-.13,-.02)--(-.02,-.02)--(-.055,-.19)--(.14,.048)--(.028,.048)--(.075,.18)--cycle;
  }},
  pics/jvchat/.style={code={
    \draw[pic actions,line width=.7pt,rounded corners=1pt]
      (-.145,-.072)--(-.082,-.072)--(-.105,-.145)--(.005,-.072)--(.145,-.072)--(.145,.115)--(-.145,.115)--cycle;
    \foreach \x in {-.078,0,.078}{\fill[pic actions] (\x,.022) circle (.013);}
  }}
]
\path[use as bounding box] (0,0) rectangle (17.60,-4.23);

% =========================================================================
% (a) System Two: Generative LLM/VLM
% =========================================================================
\path[fill=jvWarmBg,draw=jvWarm!38,line width=.65pt,rounded corners=4.5pt] (0,0) rectangle (8.60,-3.34);
\node[anchor=west,font=\sffamily\fontsize{8.6}{10.0}\selectfont\bfseries,text=jvWarm] at (.26,-.30) {(a) System Two: Generative LLM/VLM};
\node[anchor=east,font=\sffamily\fontsize{6.8}{7.8}\selectfont\bfseries,text=jvWarm!85] at (8.36,-.30) {Text response};

\path[fill=jvWarm!10,rounded corners=2.5pt] (.26,-.54) rectangle (8.36,-.86);
\pic[draw=jvWarm,scale=.72] at (.48,-.70) {jvclock};
\node[anchor=west,font=\sffamily\fontsize{6.9}{8.0}\selectfont\bfseries,text=jvWarm] at (.72,-.70) {Generate the response one token at a time};

\path[fill=white,draw=jvWarm!55,line width=.75pt,rounded corners=3.5pt] (.26,-1.04) rectangle (1.64,-2.28);
\pic[draw=jvWarm,fill=jvWarm,scale=1.12] at (.95,-1.50) {jvchat};
\node[font=\sffamily\fontsize{7.3}{8.5}\selectfont\bfseries,text=jvWarm] at (.95,-1.96) {LLM / VLM};

\draw[->,draw=jvWarm!80,line width=.8pt] (1.68,-1.66)--(2.02,-1.66);

\path[fill=white,draw=jvWarm!35,line width=.55pt,rounded corners=3.5pt] (2.06,-1.04) rectangle (6.14,-2.28);
\node[anchor=north west,text width=3.76cm,font=\rmfamily\fontsize{7.9}{9.4}\selectfont\itshape,text=jvInk] at (2.22,-1.18) {\textquotedblleft I would use \textbf{Option A} to remove the noise first.\textquotedblright};
\node[anchor=west,font=\sffamily\fontsize{6.7}{7.8}\selectfont,text=jvMuted] at (2.22,-2.04) {\texttt{I} $\rightarrow$ \texttt{would} $\rightarrow$ \texttt{use} $\cdots$};

\draw[->,draw=jvWarm!80,line width=.8pt] (6.18,-1.66)--(6.50,-1.66);

\path[fill=white,draw=jvWarm!35,line width=.55pt,rounded corners=3.5pt] (6.54,-1.04) rectangle (8.36,-2.28);
\node[font=\sffamily\fontsize{7.2}{8.3}\selectfont\bfseries,text=jvWarm] at (7.45,-1.22) {Parse text};
\node[anchor=west,font=\sffamily\fontsize{7.3}{8.4}\selectfont\bfseries,text=jvInk] at (6.70,-1.49) {A \ {\mdseries\sffamily\fontsize{6.7}{7.7}\selectfont\color{jvWarm}chosen}};
\foreach \yy/\lb in {-1.71/B,-1.93/C,-2.15/D}{
  \node[anchor=west,font=\sffamily\fontsize{6.8}{7.8}\selectfont,text=jvMuted] at (6.70,\yy) {\lb};
  \draw[jvLine!95!black,densely dashed,line width=.45pt] (6.96,\yy-.04) rectangle ++(.96,.08);
  \node[anchor=west,font=\sffamily\fontsize{6.8}{7.8}\selectfont,text=jvMuted] at (8.00,\yy) {?};
}

\node[anchor=west,font=\sffamily\fontsize{7.4}{8.6}\selectfont,text=jvWarm!95!black] at (.28,-2.62) {\textbf{Output}\quad The agent extracts the tool name from the response.};
\node[anchor=west,font=\sffamily\fontsize{6.8}{7.9}\selectfont,text=jvMuted] at (.28,-3.04) {Decode a response $\longrightarrow$ Parse the text $\longrightarrow$ Identify the action};

% =========================================================================
% (b) System One: Jev Typed Decisions
% =========================================================================
\path[fill=jvBlueBg,draw=jvBlue!48,line width=.7pt,rounded corners=4.5pt] (9.00,0) rectangle (17.60,-3.34);
\node[anchor=west,font=\sffamily\fontsize{8.6}{10.0}\selectfont\bfseries,text=jvBlueD] at (9.26,-.30) {(b) System One: Jev};
\node[anchor=east,font=\sffamily\fontsize{6.8}{7.8}\selectfont\bfseries,text=jvBlue] at (17.36,-.30) {Typed decision};

\path[fill=jvBlue!12,rounded corners=2.5pt] (9.26,-.54) rectangle (17.36,-.86);
\pic[scale=.72] at (9.48,-.70) {jvbolt};
\node[anchor=west,font=\sffamily\fontsize{6.9}{8.0}\selectfont\bfseries,text=jvBlueD] at (9.72,-.70) {Predict all probabilities in one pass};

\path[fill=white,draw=jvBlue!80,line width=.85pt,rounded corners=3.5pt] (9.26,-1.04) rectangle (10.70,-2.28);
\pic[scale=1.12] at (9.98,-1.50) {jvbolt};
\node[font=\sffamily\fontsize{7.4}{8.5}\selectfont\bfseries,text=jvBlueD] at (9.98,-1.96) {Jev Model};

\draw[->,draw=jvBlue,line width=.85pt] (10.74,-1.66)--(11.08,-1.66);

\path[fill=white,draw=jvBlue!38,line width=.55pt,rounded corners=3.5pt] (11.12,-1.04) rectangle (17.36,-2.28);
\node[anchor=west,font=\sffamily\fontsize{7.1}{8.2}\selectfont\bfseries,text=jvBlueD] at (11.30,-1.22) {Choice {\mdseries\sffamily\fontsize{6.4}{7.4}\selectfont\color{jvMuted}(illustrative probabilities)}};
\node[anchor=east,font=\sffamily\fontsize{6.3}{7.3}\selectfont,text=jvMuted] at (17.18,-1.22) {1 pass $\cdot$ no parser};

\foreach \yy/\lb/\vv/\hi in {-1.49/A/0.71/1, -1.71/B/0.16/0, -1.93/C/0.08/0, -2.15/D/0.05/0}{
  \node[anchor=west,font=\sffamily\fontsize{7.3}{8.4}\selectfont\bfseries] at (11.32,\yy) {\lb};
  \path[fill=jvTrack,rounded corners=.6pt] (11.70,\yy-.048) rectangle ++(4.50,.096);
  \ifnum\hi=1
    \path[fill=jvBlue,rounded corners=.6pt] (11.70,\yy-.048) rectangle ++({4.50*\vv},.096);
    \node[anchor=east,font=\sffamily\fontsize{7.5}{8.6}\selectfont\bfseries,text=jvBlueD] at (17.16,\yy) {\vv};
  \else
    \path[fill=jvMuted!60,rounded corners=.6pt] (11.70,\yy-.048) rectangle ++({4.50*\vv},.096);
    \node[anchor=east,font=\sffamily\fontsize{6.8}{7.8}\selectfont,text=jvMuted] at (17.16,\yy) {\vv};
  \fi
}

\node[anchor=west,font=\sffamily\fontsize{7.4}{8.6}\selectfont,text=jvBlueD] at (9.28,-2.62) {\textbf{Output}\quad The agent selects the most probable action.};
\node[anchor=west,font=\sffamily\fontsize{6.8}{7.9}\selectfont,text=jvBlueD!85!black] at (9.28,-3.04) {List all options $\longrightarrow$ One forward pass $\longrightarrow$ Select an action};

% =========================================================================
\path[fill=jvBlueBg,draw=jvBlue!48,line width=.7pt,rounded corners=4.5pt] (0,-3.52) rectangle (17.60,-4.20);
\node[font=\sffamily\fontsize{9.2}{10.6}\selectfont\bfseries,text=jvBlueD] (jvQuestion) at (9.08,-3.86) {Can System One decisions enable effective and efficient agentic image restoration?};
\node[circle,fill=jvBlue,minimum size=.40cm,font=\sffamily\fontsize{9.2}{10.6}\selectfont\bfseries,text=white] at ([xshift=-.36cm]jvQuestion.west) {?};

\end{tikzpicture}%
\endgroup%
}
\caption{\textbf{Choosing the next restoration action.} Both agents can denoise (A, B), dehaze (C), or stop (D).
(a) An LLM or VLM generates a response that the agent parses to identify the tool.
(b) Jev~\cite{typesafe2026jev} predicts all four probabilities in one pass.}
\label{fig:decision}
\end{figure*}

All-in-one models such as AirNet~\cite{li2022airnet}, PromptIR~\cite{potlapalli2023promptir}, and MiOIR~\cite{kong2024mioir} address multiple restoration tasks with a shared network.
They adapt to different degradations but leave the order of individual corrections implicit.
In \emph{agentic image restoration}, AgenticIR~\cite{zhu2025agenticir}, MAIR~\cite{jiang2025mair}, and 4KAgent~\cite{zuo2025fourkagent} explicitly compose specialized tools into restoration sequences.
Text-based agents parse instructions generated by a large language model (LLM) or vision-language model (VLM)~\cite{chen2024restoreagent,jia2026tiragent} (\cref{fig:decision}a).
A plan may specify denoising without identifying a particular denoiser.
Testing candidate tools adds to the latency of plan generation and parsing.
AgenticIR uses DepictQA to assess residual degradation after each trial and determine whether to evaluate another tool.
4KAgent ranks candidate outputs using image quality metrics and HPSv2 and can backtrack if none meets its quality criterion.
With its original set of 55 tools, 4KAgent discards 81.6\% of tool outputs in our timing study (\cref{sec:exp_main}).

Under Jev's recently introduced \emph{System One} paradigm~\cite{typesafe2026jev,weng2026ownjev}, a model predicts a probability distribution over predefined options in one forward pass without generating or parsing text (\cref{fig:decision}b).
A predefined toolbox of frozen restoration specialists and a stopping action define such a set.
To avoid tool trials, the agent must anticipate the effect of each action on the final image before executing it.
Two factors complicate this decision.
First, \emph{the value of a tool depends on subsequent operations}.
Each tool changes the input to the next. An operation with limited immediate benefit may enable later gains that single-step evaluation overlooks.
In \cref{fig:data}a, deraining a low-light image yields the largest immediate gain, yet our highest-scoring offline trajectory begins with brightening.
Second, \emph{the preferred trajectory depends on the restoration goal}.
Texture enhancement can improve perceptual quality while reducing fidelity to the original scene~\cite{blau2018perception,fei2026lucidnft}.
For the hazy, defocused image in \cref{fig:motivation}b, the fidelity oracle trajectory removes haze before correcting defocus.
The perceptual oracle trajectory reverses the order of these tasks, switches dehazers, and adds super-resolution.
The goal can thus affect tool selection, execution order, and the stopping point.

We introduce \textbf{\ours}, which reformulates agentic image restoration as sequential decision making under Jev's System One paradigm.
Given the current image and goal, \ours predicts a probability distribution over 23 tools spanning eight degradation types and \STOP in one forward pass.
The agent selects the most probable action and repeats the decision on each updated image (\cref{fig:method}b).
We evaluate offline restoration trajectories separately for fidelity, perceptual quality, and a balance of both.
At both initial and intermediate states, we credit each tool with the highest score on its search branch after deducting operation costs.
The resulting target distribution favors \STOP when further gains are marginal.
We train a single model to predict these distributions from the current image and the goal used to evaluate the trajectories. The model can thus select different actions for the same image under different goals.
Our contributions are threefold.
\begin{itemize}[topsep=0.35em,itemsep=0.35em]
    \item We reformulate agentic image restoration under Jev's System One paradigm, unifying tool selection and stopping in a single decision at each step.
    \item We derive goal-conditioned supervision from offline restoration trajectories, incorporating the effects of later operations into each decision.
    \item In every MiO100 group, \ours achieves the lowest LPIPS in balanced mode and the highest MANIQA, CLIP-IQA, and MUSIQ in perceptual mode among all compared methods (\cref{tab:mio100_main}). With models preloaded, balanced \ours delivers end-to-end speedups of about $60\times$ over 4KAgent and $15\times$ over AgenticIR (\cref{tab:speed}).
\end{itemize}

\section{Related Work}
\label{sec:related}

\paragraph{Restoring multiple degradations.}
All-in-one models adapt a shared network to the input through learned degradation embeddings~\cite{li2022airnet}, visual prompts~\cite{potlapalli2023promptir,kong2024mioir}, CLIP features~\cite{luo2024daclip}, text instructions~\cite{conde2024instructir}, or routing by dominant degradation~\cite{jiang2024autodir}.
For adverse weather, unified models handle co-occurring rain degradations~\cite{chen2023sparserain} or combine multiple weather types via discrete codebooks~\cite{ye2023awrcp} and depth-guided prompts~\cite{chen2024t3diffweather}.
Generative approaches further leverage diffusion priors~\cite{ye2024texturepriors,fei2026lucidflux} to recover realistic detail under complex corruptions.
Agentic systems compose specialists and can revise their plans after each edit (\cref{tab:paradigm}).
AgenticIR~\cite{zhu2025agenticir} combines language-based planning with visual assessment and rollback.
MAIR~\cite{jiang2025mair} coordinates multiple agents through a language model, and HybridAgent~\cite{li2025hybridagent} routes between fast and slow decisions.
To select among candidate outputs, 4KAgent~\cite{zuo2025fourkagent} uses no-reference image quality assessment (IQA) and HPSv2, while Q-Agent~\cite{zhou2025qagent} combines five no-reference metrics to rank outputs.
In \ours, we compare candidate outputs offline when constructing training examples.

\begin{table*}[t]
\centering
\caption{\textbf{Decision interfaces and latency on 48 MiO100 images.} Single-pass decisions require one forward pass. Timed on one H200 with models preloaded and \texttt{gpt-5.6-sol}~\cite{openai2026deprecations} replacing retired GPT-4 (\cref{tab:speed,tab:supp_timing}). $^\ddagger$Default per-call loading. $^\dagger$Not timed locally.}
\label{tab:paradigm}
\footnotesize
\setlength{\tabcolsep}{4.0pt}
\resizebox{\textwidth}{!}{%
\begin{tabular}{@{}l l l c c c@{}}
\toprule
Method & Decision interface & Original models (API / local) & Single-pass & Explicit action dist. & Time per image$\downarrow$ \\
\midrule
AgenticIR~\cite{zhu2025agenticir} & Text plan \& VLM rollback & GPT-4 / DepictQA & \xmark & \xmark & 30.96\,s (604.2\,s$^\ddagger$) \\
MAIR~\cite{jiang2025mair} & Multi-agent text planning & GPT-4o / DepictQA & \xmark & \xmark & --$^\dagger$ \\
4KAgent~\cite{zuo2025fourkagent} & Text plan + run-all IQA & GPT-4 / DepictQA, Qwen2.5-VL, IQA & \xmark & \xmark & 123.45\,s (2,111.7\,s$^\ddagger$) \\
SEAR~\cite{cui2026sear} & Tree search over tool runs & GPT-4o / DepictQA & \xmark & \xmark & --$^\dagger$ \\
TIR-Agent~\cite{jia2026tiragent} & VLM text tool-call & -- / Qwen3-VL-8B & \xmark & \xmark & --$^\dagger$ \\
\midrule
\textbf{\ours} & \textbf{Typed 1-pass decision} & \textbf{-- / Qwen3.5-9B} & \cmark & \cmark & \textbf{1.67--2.93\,s} \\
\bottomrule
\end{tabular}%
}
\end{table*}

\paragraph{Learning to choose tools.}
Restoration agents can generate instructions or select actions directly.
RestoreAgent~\cite{chen2024restoreagent} generates pipelines with rollback and stopping tokens. TIR-Agent~\cite{jia2026tiragent} trains a VLM to generate tool calls through supervised learning and multi-rollout reinforcement learning.
RL-Restore~\cite{yu2018rlrestore} uses deep Q-learning to select a tool or stop, whereas recent methods use MLLM feedback and preference rankings to evaluate restoration quality or guide decisions~\cite{lu2025restorer1,lai2025snowmaster,lin2025jarvisir}.
\ours selects actions directly and learns a distribution over them from the outcomes of subsequent edits under each goal.

\paragraph{Learning from search.}
Amortizing deliberate search into a fast policy is well established in sequential control~\cite{silver2017alphazero,anthony2017exit}, and similar trajectory-comparison distillation has recently been applied to tool-calling agents in image generation~\cite{chen2026genevolve}.
In restoration, SEAR~\cite{cui2026sear} keeps tree search at test time and pairs it with a fast executor backed by an episodic memory of discovered trajectories.
Our offline search supplies a training target at each labeled intermediate image. Each tool inherits the best score found along its branch after edit costs.
We train the decision model on these targets, so inference requires neither candidate runs nor a growing memory bank.

\paragraph{Typed decisions and System One models.}
Scoring fixed option tokens in place of free-form text has roots in cloze classification~\cite{schick2021pet} and multiple-choice QA~\cite{robinson2023mcqa}.
Jev~\cite{typesafe2026jev} formalizes this interface as System One typed decisions. Weng~\etal~\cite{weng2026ownjev} reproduce it on open models with low-rank adaptation (LoRA)~\cite{hu2022lora}, and others apply it to video QA~\cite{zhu2026videojev} and multimodal reranking~\cite{liu2026rerankjev}.
For instruction-based image editing, EditJev~\cite{guan2026editjev} routes an image and an instruction to an editor.
Restoration requires a new decision after each edit, including whether any tool can still help.

\section{Method}
\label{sec:method}

Under Jev's System One paradigm, the agent must choose a tool before observing its output. Yet the value of that choice depends on later operations and the restoration goal.
\ours captures both dependencies by converting offline trajectories into a target distribution over tools and \STOP at each state (\cref{fig:data}).

\input{fig/method}
\subsection{Goal-Conditioned System One Decisions}
\label{sec:method_problem}

The preferred sequence of tools depends on how we weigh fidelity against perceptual quality.
We therefore pair the current image $x_t$ with a goal $g$ at each step and use $g$ to evaluate trajectories offline.
For the image in \cref{fig:motivation}b, the oracle trajectory starts with dehazing under the fidelity goal and defocus deblurring under the perceptual goal.
Given the state $s_t=(x_t,g)$, \ours predicts a distribution over $\mathcal A=\mathcal T\cup\{\STOP\}$ in one forward pass and selects the most probable action (\cref{fig:method}b),
\begin{equation}
(x_t,g)\ \xrightarrow{\ \text{\ours}\ }\ p_\theta(\cdot\mid x_t,g)
\ \xrightarrow{\ \argmax\ }\ a_t.
\label{eq:infer}
\end{equation}
Here $\mathcal T$ contains $K=23$ tools for eight degradation types (\cref{tab:toolbox}). If $a_t\in\mathcal T$, the state becomes $(a_t(x_t),g)$.
If $a_t=\STOP$, the agent returns $x_t$.

Offline, using the clean reference image $y$ for full-reference metrics, we evaluate each trajectory separately under the three restoration goals.
We standardize each metric $m_k$ using fixed statistics from the search data (\cref{sec:supp_data}) and compute
\begin{equation}
\score_g(x)=\sum_k w_{g,k}\,\frac{m_k(x)-\mu_k}{\sigma_k}.
\label{eq:goal}
\end{equation}
The weights in \cref{tab:goals} define three goals.
\emph{Fidelity} measures reconstruction accuracy with PSNR and SSIM~\cite{wang2004ssim}.
\emph{Perceptual} rewards visual quality through Q-Align~\cite{wu2024qalign} and UniPercept~\cite{cao2025unipercept} while penalizing content changes through LPIPS~\cite{zhang2018lpips} and DISTS~\cite{ding2020dists}.
\emph{Balanced} assigns equal absolute weight to all six metrics, giving $\score_{\mathrm{bal}}=\frac13\score_{\mathrm{fid}}+\frac23\score_{\mathrm{per}}$.

\begin{table}[t]
\centering
\caption{\textbf{Goal-score weights} $w_{g,k}$ on the $z$-normalized metrics of \cref{eq:goal} (-- denotes 0). Lower-is-better metrics take negative weights, so higher $\score_g$ is always better.}
\label{tab:goals}
\footnotesize
\setlength{\tabcolsep}{3.0pt}
\resizebox{\columnwidth}{!}{%
\begin{tabular}{@{}lcccccc@{}}
\toprule
Goal & PSNR$\uparrow$ & SSIM$\uparrow$ & Q-Align$\uparrow$ & UniPercept$\uparrow$ & LPIPS$\downarrow$ & DISTS$\downarrow$ \\
\midrule
Fidelity   & $1/2$ & $1/2$ & -- & -- & -- & -- \\
Balanced   & $1/6$ & $1/6$ & $1/6$ & $1/6$ & $-1/6$ & $-1/6$ \\
Perceptual & -- & -- & $1/4$ & $1/4$ & $-1/4$ & $-1/4$ \\
\bottomrule
\end{tabular}%
}
\end{table}

\subsection{From Trajectories to Goal-Conditioned Targets}
\label{sec:method_search}

To train Jev to anticipate the effects of later operations, we convert trajectory scores (\cref{eq:goal}) into a distribution over the next action (\cref{eq:infer}).
We organize the trajectories explored for each input into a tree. Each branch at node $n$ starts with a different tool applied to image $x_n$.
For each goal $g$, we use the highest score on each branch after deducting operation costs to construct the target $p^\star(\cdot\mid n,g)$ over all tools and \STOP.
This provides supervision at the root and at intermediate nodes, including those off the highest-scoring path (\cref{fig:supp_targets}).

\paragraph{Valuing the next tool.}
Each tool changes the input to later operations, so its immediate effect can understate its value.
We credit each tool with the largest net improvement among the sequences that use it next.
Let $\mathcal V(n)$ be the set of valid tools at node $n$ in the offline tree (\cref{sec:supp_data}). For $a\in\mathcal V(n)$, let $\Pi(n,a)$ denote the explored paths from $n$ that start with $a$ and use a valid tool at each step.
Each sequence $\pi$ ends at image $x_{n,\pi}$ and incurs a cost $c$ per operation. The gain of $a$ is
\begin{equation}
\gain_g(n,a)=
\max_{\pi\in\Pi(n,a)}
\big[\score_g(x_{n,\pi})-c|\pi|\big]-\score_g(x_n).
\label{eq:gain}
\end{equation}
\input{fig/motivation}
A sequence may end immediately after $a$ or at any explored descendant. Subtracting $\score_g(x_n)$ expresses the gain relative to stopping without changing the ranking of tools.
We compute the maxima from leaves to root (\cref{sec:supp_data}).

In \cref{fig:data}a, deraining raises the balanced score from $0.70$ to $1.52$, whereas Gamma brightening reaches only $1.02$.
The best sequence starting with Gamma scores $2.23$ after deraining and $2.31$ after four steps.
With $c=0.01$, Gamma's gain is $2.31-0.70-0.04=1.57$, exceeding those of both derainers ($1.56$ and $1.54$).

\paragraph{Deciding when to stop.}
Even the best branch may yield too little improvement to justify another operation.
We assign $\gain_g(n,\STOP)=\delta_g$. Then \STOP ranks first if
\[
\max_{a\in\mathcal V(n)}\gain_g(n,a)<\delta_g .
\]
The goal-specific threshold $\delta_g$ affects only the current target. It does not enter the gain calculation in \cref{eq:gain}.

At $x_2$ in \cref{fig:data}a, the best continuation yields a net gain below the balanced stopping threshold $\delta_{\mathrm{bal}}=0.08$.
Thus \STOP ranks first at $x_2$, but the gain still contributes to the brightening branch at $x_0$.
The partial-expansion filter (\cref{eq:filter}) separately determines which states enter the loss. For this goal, it retains $x_0$ and $x_1'$ and excludes $x_1$ and $x_2$.

\paragraph{Constructing the target distribution.}
\input{fig/data}
A flat softmax can favor a category simply because it contains more tools.
We therefore assign probability to each category based on its best tool, then distribute that probability among its members.

The partition $\mathcal P$ of $\mathcal A$ comprises eight restoration tasks and the singleton $\{\STOP\}$.
A softmax over the highest valid gain in each group gives the group probabilities $q_P$.
The conditional distribution $r(a\mid P)$ divides $q_P$ among the actions in $P$ (\cref{sec:supp_data}), giving
\begin{equation}
p^\star(a\mid n,g)=q_P\,r(a\mid P),\qquad a\in P.
\label{eq:label}
\end{equation}

In \cref{fig:data}b, both derainers have lower gains than Gamma, yet a flat softmax assigns them $0.55$ in total and Gamma $0.45$.
Grouping gives brightening $0.56$ and deraining $0.44$, preventing multi-tool categories from biasing the soft cross-entropy policy toward larger groups. Duplicating a derainer would leave both group probabilities unchanged.
Each retained state $(x_n,g)$ and its distribution $p^\star(\cdot\mid n,g)$ form one training example (\cref{fig:data}c).

\begin{table}[t]
\centering
\caption{\textbf{\ours uses 23 of the 55 tools listed for 4KAgent}~\cite{zuo2025fourkagent}, marked in \textbf{bold}: 20 neural operators with the same pretrained weights and 3 classical brightening operators, covering eight general degradation categories.}
\label{tab:toolbox}
\scriptsize
\setlength{\tabcolsep}{3pt}
\resizebox{\columnwidth}{!}{%
\begin{tabular}{@{}l >{\raggedright\arraybackslash}p{6.0cm} c@{}}
\toprule
Task & 4KAgent toolbox (ours in bold) & Ours \\
\midrule
Motion blur & \textbf{Restormer}~\cite{zamir2022restormer}, \textbf{X-Restormer}~\cite{chen2024xrestormer}, EVSSM, LaKDNet, MAXIM, MPRNet, NAFNet & 2 \\
Defocus blur & \textbf{Restormer}, \textbf{LaKDNet}~\cite{ruan2023lakdnet}, \textbf{DRBNet}~\cite{ruan2022drbnet}, ConvIR, DiffPlugin, IFAN & 3 \\
Haze & \textbf{X-Restormer}, \textbf{RIDCP}~\cite{wu2023ridcp}, \textbf{DehazeFormer}~\cite{song2023dehazeformer}, DiffPlugin, MAXIM & 3 \\
Rain & \textbf{X-Restormer}, \textbf{Restormer}, \textbf{MPRNet}~\cite{zamir2021mprnet}, DiffPlugin, MAXIM & 3 \\
Noise & \textbf{X-Restormer}, \textbf{SwinIR}~\cite{liang2021swinir} \textbf{($\sigma{=}15$)}, \textbf{SwinIR ($\sigma{=}50$)}, MAXIM, MPRNet, NAFNet, Restormer & 3 \\
JPEG & \textbf{FBCNN}~\cite{jiang2021fbcnn} \textbf{(blind)}, \textbf{SwinIR}, FBCNN (QF~5), FBCNN (QF~90) & 2 \\
Low light & \textbf{Gamma}, \textbf{Constant shift}, \textbf{CLAHE}, DiffPlugin, FourierDiff, MAXIM & 3 \\
Super-res. & \textbf{HAT-L}, \textbf{Real-HAT-GAN}~\cite{chen2023hat}, \textbf{OSEDiff}~\cite{wu2024osediff}, \textbf{PiSA-SR}~\cite{sun2025pisasr}, DiffBIR, DRCT, HMA, SwinIR, SwinIR (Real-ISR), SwinFIR, X-Restormer & 4 \\
Face & GFPGAN, CodeFormer, DiffFace & 0 \\
Old photo & BOBL & 0 \\
\midrule
Total & 55 & 23 \\
\bottomrule
\end{tabular}%
}
\end{table}
\subsection{Single-Pass Decisions with Jev}
\label{sec:method_model}

A single Jev model serves all three goals. The prompt (\cref{tab:supp_prompt}) pairs the image and goal with the 23 tools in \cref{tab:toolbox} and \STOP. We read all 24 option logits in parallel~\cite{typesafe2026jev,weng2026ownjev} and normalize them jointly to obtain $p_\theta$.
Grouping affects only the targets. All 23 tools and \STOP compete directly at inference (\cref{eq:model}).

Using ms-swift~\cite{zhao2024swift}, we fine-tune Qwen3.5-9B~\cite{qwen2026qwen35} with LoRA~\cite{hu2022lora}. Training minimizes the cross-entropy
\begin{equation}
\mathcal L(\theta)=-\mathbb E_{(n,g)}
\sum_{a\in\mathcal A}p^\star(a\mid n,g)\log p_\theta(a\mid x_n,g).
\label{eq:loss}
\end{equation}
We calibrate a shared temperature on held-out examples (\cref{sec:supp_train}).

At each step, the agent executes only the selected tool and reapplies \cref{eq:infer} to the updated image with the goal held fixed.
It returns the current image upon selecting \STOP or after six edits. Each decision takes one forward pass, with no text generation or tool trials.

\section{Experiments}
\label{sec:exp}

\subsection{Experimental Setup}
\label{sec:exp_setup}

We jointly fine-tune a single Qwen3.5-9B model for all three goals on offline trajectories from LSDIR~\cite{li2023lsdir} (\cref{tab:supp_data,tab:supp_train}). At each step, it selects one of 23 tools from 4KAgent~\cite{zuo2025fourkagent} or \STOP (\cref{tab:toolbox}). We allow six decisions and change only the goal phrase across modes. We compare \ours with six all-in-one models and five agents on 1,440 MiO100 images~\cite{zhu2025agenticir} with two (A, B) or three (C) degradations. Low-resolution inputs are upsampled by bicubic interpolation. We evaluate full-reference quality with PSNR, SSIM~\cite{wang2004ssim}, and LPIPS~\cite{zhang2018lpips}. For no-reference quality, we report MANIQA~\cite{yang2022maniqa}, CLIP-IQA~\cite{wang2023clipiqa}, and MUSIQ~\cite{ke2021musiq}, none of which are used in constructing the training targets. We use published baseline scores in \cref{tab:mio100_main} and run AgenticIR and 4KAgent locally for timing and image comparisons (\cref{sec:supp_protocol,sec:supp_timing}).

% Keep the complete comparison and its qualitative examples together on one float page.
\renewcommand{\dblfloatpagefraction}{0.88}
\begin{table*}[tp]
\centering
\caption{\textbf{Restoration quality on MiO100.} We compare six all-in-one models (results from AgenticIR~\cite{zhu2025agenticir}), five agents (results from their respective papers), and one \ours model under three goals. PSNR and SSIM follow each method's reported convention (RGB/YIQ or YCbCr Y). We score \ours under both conventions. The 4KAgent results use \texttt{GenMIR\_P}. \best{Best} and \second{second best} in each column.}
\label{tab:mio100_main}
\scriptsize
\setlength{\tabcolsep}{1.2pt}
\resizebox{\textwidth}{!}{%
\begin{tabular}{@{}l cccccccc @{\hspace{6pt}} cccccccc @{\hspace{6pt}} cccccccc@{}}
\toprule
& \multicolumn{8}{c}{Group A} & \multicolumn{8}{c}{Group B} & \multicolumn{8}{c}{Group C} \\
\cmidrule(lr){2-9}\cmidrule(lr){10-17}\cmidrule(lr){18-25}
Method & \shortstack{\tiny PSNR$\uparrow$\\\tiny RGB} & \shortstack{\tiny PSNR$\uparrow$\\\tiny Y} & \shortstack{\tiny SSIM$\uparrow$\\\tiny YIQ} & \shortstack{\tiny SSIM$\uparrow$\\\tiny Y} & \shortstack{\tiny LPIPS\\\tiny $\downarrow$} & \shortstack{\tiny MANIQA\\\tiny $\uparrow$} & \shortstack{\tiny CLIP-IQA\\\tiny $\uparrow$} & \shortstack{\tiny MUSIQ\\\tiny $\uparrow$} & \shortstack{\tiny PSNR$\uparrow$\\\tiny RGB} & \shortstack{\tiny PSNR$\uparrow$\\\tiny Y} & \shortstack{\tiny SSIM$\uparrow$\\\tiny YIQ} & \shortstack{\tiny SSIM$\uparrow$\\\tiny Y} & \shortstack{\tiny LPIPS\\\tiny $\downarrow$} & \shortstack{\tiny MANIQA\\\tiny $\uparrow$} & \shortstack{\tiny CLIP-IQA\\\tiny $\uparrow$} & \shortstack{\tiny MUSIQ\\\tiny $\uparrow$} & \shortstack{\tiny PSNR$\uparrow$\\\tiny RGB} & \shortstack{\tiny PSNR$\uparrow$\\\tiny Y} & \shortstack{\tiny SSIM$\uparrow$\\\tiny YIQ} & \shortstack{\tiny SSIM$\uparrow$\\\tiny Y} & \shortstack{\tiny LPIPS\\\tiny $\downarrow$} & \shortstack{\tiny MANIQA\\\tiny $\uparrow$} & \shortstack{\tiny CLIP-IQA\\\tiny $\uparrow$} & \shortstack{\tiny MUSIQ\\\tiny $\uparrow$} \\
\midrule
Input & 18.45 & 20.20 & 0.557 & 0.613 & 0.506 & 0.248 & 0.401 & 39.61 & 18.86 & 20.64 & 0.554 & 0.600 & 0.539 & 0.269 & 0.417 & 41.24 & 16.84 & 18.73 & 0.438 & 0.497 & 0.688 & 0.190 & 0.378 & 27.24 \\
\midrule
AirNet~\cite{li2022airnet} & 19.13 & -- & 0.602 & -- & 0.428 & 0.258 & 0.393 & 42.46 & 19.31 & -- & 0.657 & -- & 0.367 & 0.288 & 0.427 & 47.88 & 17.95 & -- & 0.514 & -- & 0.578 & 0.185 & 0.311 & 30.12 \\
PromptIR~\cite{potlapalli2023promptir} & 20.06 & -- & 0.609 & -- & 0.413 & 0.263 & 0.401 & 42.62 & 20.47 & -- & 0.670 & -- & 0.337 & 0.289 & 0.429 & 48.10 & 18.51 & -- & 0.517 & -- & 0.576 & 0.191 & 0.310 & 29.71 \\
MiOIR~\cite{kong2024mioir} & 20.84 & -- & 0.656 & -- & 0.371 & 0.245 & 0.393 & 47.82 & 20.56 & -- & 0.691 & -- & 0.324 & 0.264 & 0.433 & 51.87 & 15.63 & -- & 0.490 & -- & 0.538 & 0.172 & 0.289 & 37.95 \\
DA-CLIP~\cite{luo2024daclip} & 19.58 & -- & 0.603 & -- & 0.427 & 0.242 & 0.414 & 42.51 & 18.56 & -- & 0.595 & -- & 0.441 & 0.243 & 0.415 & 43.70 & 18.53 & -- & 0.532 & -- & 0.533 & 0.192 & 0.348 & 33.87 \\
InstructIR~\cite{conde2024instructir} & 18.03 & -- & 0.575 & -- & 0.443 & 0.266 & 0.353 & 45.77 & 18.34 & -- & 0.624 & -- & 0.407 & 0.302 & 0.379 & 50.94 & 17.09 & -- & 0.513 & -- & 0.558 & 0.173 & 0.254 & 33.69 \\
AutoDIR~\cite{jiang2024autodir} & 19.64 & -- & 0.629 & -- & 0.397 & 0.250 & 0.377 & 47.01 & 19.90 & -- & 0.664 & -- & 0.354 & 0.253 & 0.399 & 49.64 & 18.61 & -- & 0.544 & -- & 0.502 & 0.204 & 0.294 & 37.86 \\
\midrule
AgenticIR~\cite{zhu2025agenticir} & 21.04 & -- & 0.682 & -- & 0.315 & 0.307 & 0.447 & 56.88 & 20.55 & -- & 0.701 & -- & 0.307 & 0.320 & 0.465 & 57.57 & 18.82 & -- & 0.547 & -- & 0.449 & 0.270 & 0.395 & 48.68 \\
MAIR~\cite{jiang2025mair} & 21.02 & -- & 0.671 & -- & 0.296 & 0.333 & 0.475 & 59.19 & 20.92 & -- & 0.700 & -- & 0.279 & 0.354 & 0.508 & 60.98 & 19.42 & -- & 0.554 & -- & 0.414 & 0.280 & 0.424 & 51.36 \\
4KAgent~\cite{zuo2025fourkagent} & -- & 21.48 & -- & 0.672 & 0.302 & 0.375 & 0.554 & 63.19 & -- & 20.95 & -- & 0.673 & 0.302 & 0.373 & 0.550 & 62.69 & -- & 19.77 & -- & 0.563 & 0.427 & 0.354 & 0.523 & 55.56 \\
SEAR~\cite{cui2026sear} & -- & 21.80 & -- & \second{0.696} & 0.302 & 0.341 & 0.504 & 61.29 & -- & 22.13 & -- & \second{0.725} & 0.289 & 0.345 & 0.513 & 60.65 & -- & \second{20.61} & -- & \second{0.593} & 0.417 & 0.274 & 0.442 & 52.73 \\
TIR-Agent~\cite{jia2026tiragent} & \best{22.07} & -- & \second{0.694} & -- & 0.287 & 0.391 & 0.545 & 63.69 & \best{22.80} & -- & \best{0.734} & -- & 0.273 & 0.400 & 0.549 & 65.24 & \second{19.53} & -- & \second{0.564} & -- & 0.412 & 0.374 & 0.549 & 56.93 \\
\midrule
\textbf{\ours}, fidelity & \second{21.89} & \best{23.62} & \best{0.708} & \best{0.749} & 0.307 & 0.310 & 0.438 & 56.20 & \second{22.13} & \best{23.84} & \second{0.728} & \best{0.767} & 0.308 & 0.307 & 0.438 & 55.72 & \best{19.94} & \best{21.58} & \best{0.590} & \best{0.635} & 0.440 & 0.250 & 0.361 & 45.81 \\
\textbf{\ours}, balanced & 20.57 & \second{22.28} & 0.648 & 0.687 & \best{0.247} & \second{0.434} & \second{0.648} & \second{69.17} & 20.91 & \second{22.60} & 0.668 & 0.708 & \best{0.229} & \second{0.443} & \second{0.654} & \second{70.11} & 18.26 & 19.87 & 0.515 & 0.559 & \best{0.318} & \second{0.442} & \second{0.677} & \second{69.41} \\
\textbf{\ours}, perceptual & 19.61 & 21.27 & 0.608 & 0.650 & \second{0.260} & \best{0.450} & \best{0.679} & \best{69.95} & 19.80 & 21.43 & 0.635 & 0.682 & \second{0.242} & \best{0.451} & \best{0.669} & \best{70.30} & 17.90 & 19.50 & 0.504 & 0.547 & \second{0.328} & \best{0.444} & \best{0.687} & \best{69.54} \\
\bottomrule
\end{tabular}%
}
\end{table*}

\input{fig/qual}
% Fig. 6. The caption distinguishes full-benchmark quality from subset timing.
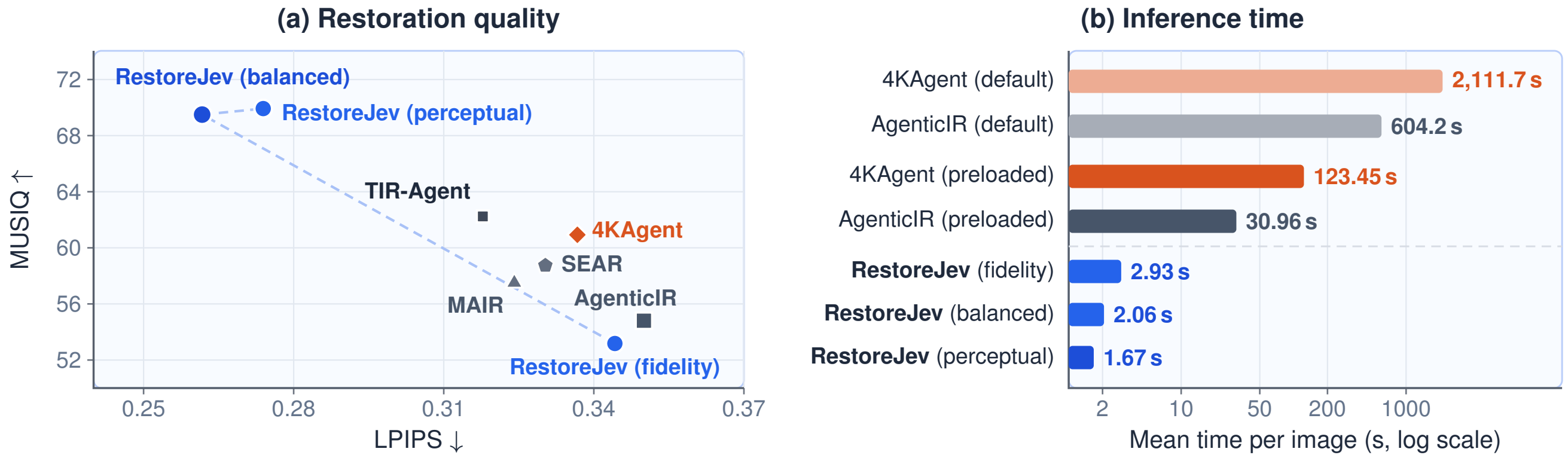
\begin{figure*}[t]
\centering
\resizebox{\textwidth}{!}{%
\begingroup
\definecolor{stInk}{HTML}{1E293B}%
\definecolor{stMuted}{HTML}{64748B}%
\definecolor{stGrid}{HTML}{E2E8F0}%
\definecolor{stBg}{HTML}{F8FAFC}%
\definecolor{stBlue}{HTML}{2563EB}%
\definecolor{stBlueD}{HTML}{1D4ED8}%
\definecolor{stBlueBg}{HTML}{EFF6FF}%
\definecolor{stWarm}{HTML}{D9531E}%
\definecolor{stSlate}{HTML}{475569}%
\definecolor{stTeal}{HTML}{0D9488}%
\definecolor{stPurple}{HTML}{7C3AED}%
\definecolor{stGold}{HTML}{B45309}%
\begin{tikzpicture}[
  x=1cm,y=1cm,font=\sffamily\fontsize{8.0}{9.4}\selectfont,
  text=stInk, >={Latex[length=1.45mm,width=1.05mm]},
  every node/.style={inner sep=0pt},
  tick/.style={font=\sffamily\fontsize{7.1}{8.2}\selectfont,text=stMuted},
  axlbl/.style={font=\sffamily\fontsize{7.7}{8.8}\selectfont,text=stInk},
  ptitle/.style={font=\sffamily\fontsize{8.5}{9.8}\selectfont\bfseries,text=stInk},
  ptlbl/.style={font=\sffamily\fontsize{7.0}{8.0}\selectfont\bfseries},
]
\path[use as bounding box] (0,0) rectangle (17.6,-5.18);

% =========================================================================
% (a) LEFT: MiO100 Benchmark Quality — LPIPS vs MUSIQ (all 1,440 images, Tab. 4)
%     x (LPIPS in [0.24, 0.37], lower is better): x = 1.05 + (lp - 0.24)/0.13 * 7.25
%     y (MUSIQ in [50, 72], higher better):         y = -4.34 + (mq - 50)/22 * 3.44
% =========================================================================
\node[ptitle] at (4.675,-.24) {(a) Restoration quality};
\path[fill=stBlueBg!45,draw=stBlue!32,line width=.55pt,rounded corners=2.5pt] (1.05,-.58) rectangle (8.30,-4.34);

% X gridlines (LPIPS: 0.25, 0.28, 0.31, 0.34, 0.37)
\foreach \lp in {0.25, 0.28, 0.31, 0.34, 0.37}{
  \pgfmathsetmacro{\xx}{1.05 + (\lp - 0.24)/0.13 * 7.25}
  \draw[stGrid,line width=.42pt] (\xx,-.58)--(\xx,-4.34);
  \draw[stInk!65,line width=.5pt] (\xx,-4.34)--(\xx,-4.41);
  \node[tick,anchor=north] at (\xx,-4.47) {\lp};
}
% Y gridlines (MUSIQ: 52, 56, 60, 64, 68, 72)
\foreach \mq in {52, 56, 60, 64, 68, 72}{
  \pgfmathsetmacro{\yy}{-4.34 + (\mq - 50)/22.0 * 3.44}
  \draw[stGrid,line width=.42pt] (1.05,\yy)--(8.30,\yy);
  \draw[stInk!65,line width=.5pt] (1.05,\yy)--(0.98,\yy);
  \node[tick,anchor=east] at (0.92,\yy) {\mq};
}
\draw[stInk!75,line width=.65pt] (1.05,-.58)--(1.05,-4.34)--(8.30,-4.34);
\node[axlbl,rotate=90,anchor=south] at (.38,-2.46) {MUSIQ $\uparrow$};
\node[axlbl,anchor=north] at (4.675,-4.80) {LPIPS $\downarrow$};

% Connect RestoreJev 3 goals softly to show single-model frontier
% fid: (0.3442, 53.18) -> x=6.861, y=-3.843
% bal: (0.2617, 69.50) -> x=2.260, y=-1.291
% per: (0.2739, 69.93) -> x=2.941, y=-1.224
\draw[stBlue!40,densely dashed,line width=.8pt] (6.861,-3.843)--(2.260,-1.291)--(2.941,-1.224);

% Competing agents (all 5 from Tab. 4, 1,440-image weighted means):
% AgenticIR: (0.3500, 54.79) -> x=7.185, y=-3.589
% MAIR:      (0.3241, 57.51) -> x=5.740, y=-3.166
% SEAR:      (0.3303, 58.73) -> x=6.086, y=-2.973
% 4KAgent:   (0.3367, 60.93) -> x=6.443, y=-2.631
% TIR-Agent: (0.3178, 62.24) -> x=5.389, y=-2.426
\node[rectangle,fill=stSlate,draw=white,line width=.7pt,minimum size=5.2pt] at (7.185,-3.589) {};
\node[ptlbl,text=stSlate,anchor=south east] at (7.56,-3.48) {AgenticIR};

\node[regular polygon,regular polygon sides=3,fill=stSlate!85,draw=white,line width=.6pt,minimum size=6.2pt] at (5.740,-3.166) {};
\node[ptlbl,text=stSlate,anchor=north east] at (5.63,-3.32) {MAIR};

\node[regular polygon,regular polygon sides=5,fill=stSlate!85,draw=white,line width=.6pt,minimum size=5.6pt] at (6.086,-2.973) {};
\node[ptlbl,text=stSlate,anchor=west] at (6.26,-2.95) {SEAR};

\node[diamond,fill=stWarm,draw=white,line width=.7pt,minimum size=6.6pt] at (6.443,-2.631) {};
\node[ptlbl,text=stWarm,anchor=west] at (6.60,-2.60) {4KAgent};

\node[regular polygon,regular polygon sides=4,fill=stInk!85,draw=white,line width=.7pt,minimum size=5.4pt] at (5.389,-2.426) {};
\node[ptlbl,text=stInk,anchor=south east] at (5.26,-2.29) {TIR-Agent};

% RestoreJev points (shared weights, 3 goals)
\node[circle,fill=stBlue,draw=white,line width=.75pt,minimum size=5.6pt] at (6.861,-3.843) {};
\node[ptlbl,text=stBlue,anchor=north] at (6.861,-4.00) {\ours (fidelity)};

\node[circle,fill=stBlueD,draw=white,line width=.75pt,minimum size=6.0pt] at (2.260,-1.291) {};
\node[ptlbl,text=stBlueD,anchor=south] at (2.60,-1.01) {\ours (balanced)};

\node[circle,fill=stBlue,draw=white,line width=.75pt,minimum size=5.6pt] at (2.941,-1.224) {};
\node[ptlbl,text=stBlue,anchor=west] at (3.14,-1.29) {\ours (perceptual)};

% =========================================================================
% (b) RIGHT: Measured 1x H200 Latency per Image (log scale, Tab. 5)
%     x from 11.92 (width 4.58) for log10(t) in [log10(1), log10(4500)] = [0, 3.6532]
% =========================================================================
\node[ptitle] at (13.30,-.24) {(b) Inference time};
\path[fill=stBlueBg!45,draw=stBlue!32,line width=.55pt,rounded corners=2.5pt] (11.92,-.58) rectangle (17.42,-4.34);

\def\xL{11.92}%
\def\xW{4.58}%
\def\lMin{0}% log10(1)
\def\lSpan{3.65321}% log10(4500) - log10(1)

\foreach \tv/\tl in {2/2, 10/10, 50/50, 200/200, 1000/1000}{
  \pgfmathsetmacro{\xx}{\xL + (log10(\tv) - \lMin)/\lSpan * \xW}
  \draw[stGrid,line width=.42pt] (\xx,-.58)--(\xx,-4.34);
  \draw[stInk!65,line width=.5pt] (\xx,-4.34)--(\xx,-4.41);
  \node[tick,anchor=north] at (\xx,-4.47) {\tl};
}
\draw[stInk!75,line width=.65pt] (11.92,-.58)--(11.92,-4.34)--(17.42,-4.34);
\node[axlbl,anchor=north] at (14.67,-4.80) {Mean time per image (s, log scale)};

% 7 clean horizontal bars (top to bottom):
% y positions: -0.92, -1.42, -1.96, -2.46, -3.02, -3.50, -3.98
\foreach \yy/\lbl/\val/\vstr/\col/\tcol in {
  -0.92/{4KAgent (default)}/2111.7/{2,111.7\,s}/stWarm!48/stWarm,
  -1.42/{AgenticIR (default)}/604.2/{604.2\,s}/stSlate!48/stSlate,
  -1.98/{4KAgent (preloaded)}/123.45/{123.45\,s}/stWarm/stWarm,
  -2.48/{AgenticIR (preloaded)}/30.96/{30.96\,s}/stSlate/stSlate,
  -3.04/{\textbf{\ours} (fidelity)}/2.93/{2.93\,s}/stBlue/stBlueD,
  -3.52/{\textbf{\ours} (balanced)}/2.06/{2.06\,s}/stBlue/stBlueD,
  -4.00/{\textbf{\ours} (perceptual)}/1.67/{1.67\,s}/stBlueD/stBlueD%
}{
  \pgfmathsetmacro{\bw}{(log10(\val) - \lMin)/\lSpan * \xW}
  \node[anchor=east,font=\sffamily\fontsize{7.05}{8.2}\selectfont,text=stInk] at (11.77,\yy) {\lbl};
  \path[fill=\col,rounded corners=1.2pt] (\xL,\yy-.13) rectangle ++(\bw,.26);
  \node[anchor=west,font=\sffamily\fontsize{7.05}{8.2}\selectfont\bfseries,text=\tcol] at ({\xL+\bw+.10},\yy) {\vstr};
}

% Dashed separator between competing agents and RestoreJev
\draw[stGrid!95!black,densely dashed,line width=.55pt] (11.92,-2.76)--(17.42,-2.76);

\end{tikzpicture}%
\endgroup%
}
\caption{\textbf{Restoration quality and inference time on MiO100.}
\textbf{(a)}~Mean scores over all 1,440 images (\cref{tab:mio100_main}). Baseline scores come from the literature. The dashed line connects the three goals of one \ours model.
\textbf{(b)}~We time three agents on the same 48 images using one H200 GPU with models preloaded. For both baselines, we also report the default setting with per-call loading (\cref{tab:speed,tab:supp_timing}).}
\label{fig:score_time}
\end{figure*}
\begin{table}[t]
\centering
\caption{\textbf{Mean time per image on MiO100} (seconds, one H200, 48 images). Kept/Run counts retained edits and tool calls. Decide covers Jev inference or API planning and DepictQA. Other includes image descriptions, scoring, control logic, and I/O.}
\label{tab:speed}
\footnotesize
\setlength{\tabcolsep}{3.6pt}
\renewcommand{\arraystretch}{1.12}
\resizebox{\columnwidth}{!}{%
\begin{tabular}{@{}l c r r r r@{}}
\toprule
Method & Kept/Run & Decide$\downarrow$ & Tool time$\downarrow$ & Other$\downarrow$ & Total$\downarrow$ \\
\midrule
\multicolumn{6}{@{}l}{\textit{Default (per-call loading)}} \\
AgenticIR~\cite{zhu2025agenticir} & 1.94 / 4.29 & 7.00 & 572.9 & 24.2 & 604.2 \\
4KAgent~\cite{zuo2025fourkagent} & 1.94 / 10.54 & 4.68 & 1,648 & 459 & 2,111.7 \\
\midrule
\multicolumn{6}{@{}l}{\textit{Preloaded models, original toolboxes}} \\
AgenticIR~\cite{zhu2025agenticir}$^\ast$ & 1.94 / 4.67 & 6.83 & 20.89 & 3.24 & 30.96 \\
4KAgent~\cite{zuo2025fourkagent}$^\ast$ & 1.94 / 10.54 & 3.51 & 80.58 & 39.37 & 123.45 \\
\midrule
\multicolumn{6}{@{}l}{\textit{Preloaded models, same 23 tools}} \\
4KAgent$^\ast$ & 1.94 / 5.42 & 4.76 & 24.59 & 36.71 & 66.06 \\
\addlinespace[2pt]
\textbf{\ours} (fidelity) & 2.29 / 2.29 & 0.67 & 2.26 & 0.003 & 2.93 \\
\textbf{\ours} (balanced) & 1.75 / 1.75 & 0.54 & 1.51 & 0.002 & 2.06 \\
\textbf{\ours} (perceptual) & 1.54 / 1.54 & \textbf{0.50} & \textbf{1.17} & \textbf{0.001} & \textbf{1.67} \\
\bottomrule
\end{tabular}%
}
\\[2pt]{\footnotesize\raggedright Run includes CPU tools. $^\ast$Preloaded times exclude model rebuilding. We use \texttt{gpt-5.6-sol} in place of retired GPT-4 planners~\cite{openai2026deprecations} (\cref{tab:supp_timing}).\par}
\end{table}

\subsection{Main Results}
\label{sec:exp_main}

\paragraph{Quantitative comparisons.}
Across all three groups, \ours achieves the lowest LPIPS in balanced mode and the highest MANIQA, CLIP-IQA, and MUSIQ in perceptual mode (\cref{tab:mio100_main}). Balanced mode also leads competing agents on these metrics and reduces mean LPIPS from 0.318 (TIR-Agent) to 0.262 (\cref{fig:score_time}a). Fidelity mode outperforms all six all-in-one models on every metric they report and achieves the highest reported Y-channel PSNR and SSIM in each group. TIR-Agent achieves the highest RGB PSNR in Groups~A and~B. In Group~C, fidelity \ours leads in both RGB PSNR (19.94\,dB vs.\ 19.53\,dB for TIR-Agent and 18.61\,dB for AutoDIR) and YIQ SSIM.

\paragraph{Qualitative comparisons.}
\Cref{fig:qual} pairs the restored images with the tool sequences that produced them. When noise and JPEG artifacts co-occur, both baseline agents start with JPEG artifact removal. After three retained edits, fine rock textures are barely visible. In fidelity and balanced modes, \ours preserves the rock contours with a single denoising pass. On the second image, 4KAgent loses most of the scale pattern. Balanced \ours recovers it with Real-HAT-GAN followed by X-Restormer. After the same two edits, fidelity mode adds HAT-L, sharpening the scale boundaries and raising PSNR from 21.14 to 21.44\,dB.

\paragraph{Effect of the restoration goal.}
Changing only $g$ in \cref{eq:infer} alters both the tool sequence and the resulting trade-off. Moving from fidelity to perceptual mode raises MUSIQ from 53.18 to 69.93 as RGB PSNR falls from 21.42 to 19.19\,dB. Balanced mode retains nearly the same MUSIQ (69.50) at 20.02\,dB. Fidelity and perceptual modes follow different sequences on 97.0\% of images, including 84.1\% of the 270 images where neither uses diffusion. All three goals yield distinct sequences on 33.9\% of images (\cref{sec:supp_results}). The oracle trajectories in \cref{fig:motivation}b reverse the order of two tasks and use different dehazers. At inference, balanced and perceptual modes can also apply the same two tools in opposite orders (\cref{fig:supp_qual}, top).

\paragraph{Inference cost.}
Each Jev decision takes one forward pass and executes at most one tool (\cref{sec:method_model}). We measure calls and latency on the same 48 MiO100 images for all three agents. Preloaded \ours averages 2.93, 2.06, and 1.67\,s per image in fidelity, balanced, and perceptual modes, respectively (\cref{fig:score_time}b, \cref{tab:speed}). Balanced \ours makes 1.75 calls per image, keeps every result, and runs about $15\times$ faster than AgenticIR (30.96\,s) and $60\times$ faster than 4KAgent (123.45\,s). With their original toolboxes, AgenticIR and 4KAgent each retain 1.94 edits from 4.67 and 10.54 calls, discarding 58.5\% and 81.6\% of their outputs, respectively. Non-tool overhead (Decide $+$ Other) drops from 10.07\,s and 42.88\,s to 0.54\,s. With the same 23 tools, balanced \ours is $32.1\times$ faster than 4KAgent (66.06\,s) and leads in RGB PSNR, LPIPS, and MUSIQ (\cref{sec:supp_timing}).

\renewcommand{\dblfloatpagefraction}{0.99}

\subsection{Ablation Studies}
\label{sec:exp_analysis}

\paragraph{Multi-step gains.}
Accounting for later operations in \cref{eq:gain} changes the preferred first action on 41.1\% of the 21,797 retained root--goal pairs (\cref{tab:supp_reversal}). Reversal rates are 22.8\%, 45.8\%, and 43.4\% for one, two, and three degradations, respectively. Under the fidelity goal, RGB PSNR rises from 18.97\,dB before fine-tuning to 20.92\,dB with immediate supervision and 21.42\,dB with multi-step supervision (\cref{tab:ablation}). With grouped targets, multi-step supervision improves RGB PSNR over immediate supervision in all nine goal--group comparisons and lowers mean LPIPS for every goal (\cref{tab:supp_abl}a). Across the three goals, MANIQA and CLIP-IQA each change by less than 0.004 in magnitude, and MUSIQ changes range from $-0.25$ to $+0.44$ (\cref{tab:supp_abl}b).

\begin{table}[t]
\centering
\caption{\textbf{Restoration with different training targets.}
RGB PSNR (dB) on all 1,440 MiO100 images under the fidelity goal. All rows use the same 23 tools and the default stopping rule (\cref{eq:infer}). Row (d) is \ours in \cref{tab:mio100_main}.}
\label{tab:ablation}
\footnotesize
\setlength{\tabcolsep}{2.4pt}
\renewcommand{\arraystretch}{1.13}
\resizebox{\columnwidth}{!}{%
\begin{tabular}{@{}l l rrrr@{}}
\toprule
& Training target & A & B & C & All \\
\midrule
(a) & Pretrained Qwen3.5-9B & 19.49 & 19.27 & 17.84 & 18.97 \\
(b) & Immediate, grouped & 21.46 & 21.65 & 19.33 & 20.92 \\
(c) & Multi-step, flat & 21.56 & 21.78 & 19.52 & 21.06 \\
(d) & Multi-step, grouped & \textbf{21.89} & \textbf{22.13} & \textbf{19.94} & \textbf{21.42} \\
\bottomrule
\end{tabular}%
}
\end{table}

% Fig. 7 (readout.tex): drawn natively at single-column width (8.3cm), so nominal font sizes are the printed sizes.
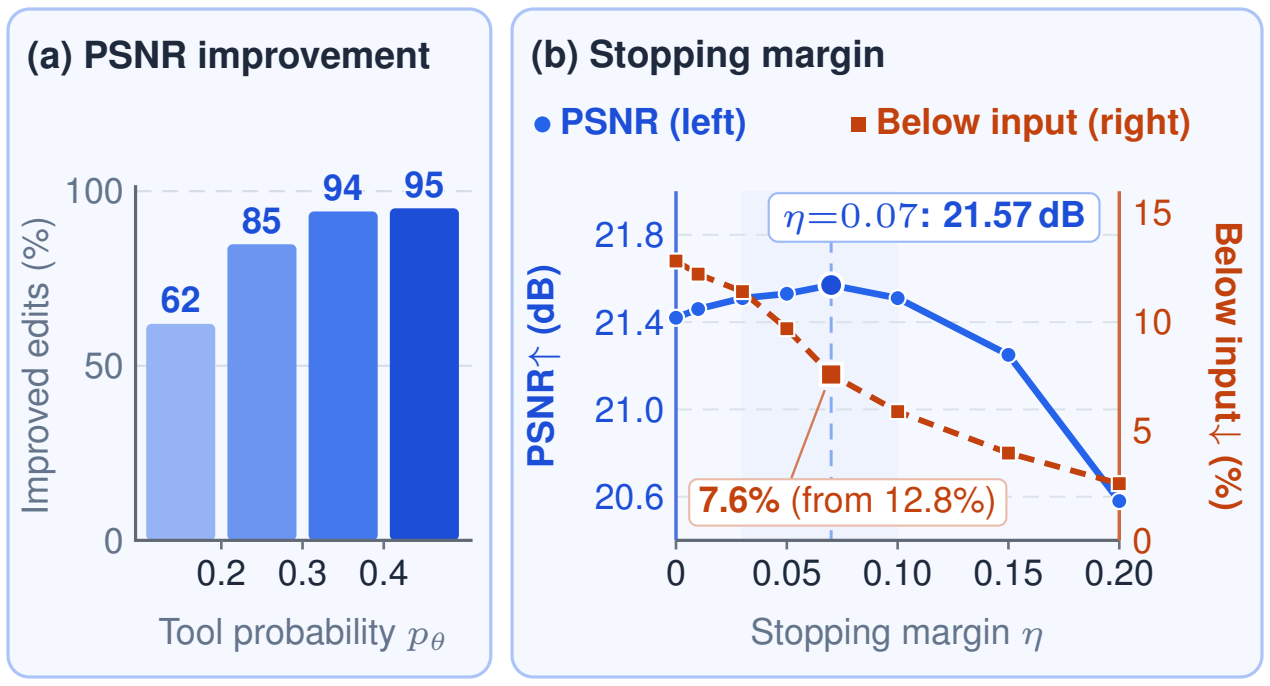
\begin{figure}[t]
\centering
\resizebox{\columnwidth}{!}{%
\begingroup
\definecolor{rdInk}{HTML}{1E293B}%
\definecolor{rdMuted}{HTML}{64748B}%
\definecolor{rdLine}{HTML}{CBD5E1}%
\definecolor{rdBlue}{HTML}{2563EB}%
\definecolor{rdBlueD}{HTML}{1D4ED8}%
\definecolor{rdBlueBg}{HTML}{EFF6FF}%
\definecolor{rdWarm}{HTML}{C2410C}%
\begin{tikzpicture}[
  x=1cm,y=1cm,font=\sffamily\fontsize{6.7}{7.7}\selectfont,
  text=rdInk, every node/.style={inner sep=0pt},
  ttl/.style={anchor=west,font=\sffamily\fontsize{7.0}{8.0}\selectfont\bfseries},
  bb/.style={font=\sffamily\fontsize{6.7}{7.7}\selectfont\bfseries},
]
\path[use as bounding box] (0,0) rectangle (8.30,-4.44);

% =========================================================================
% (a) Step reliability (fidelity mode on MiO100)
%     y-axis: 0% at -3.52, 100% at -1.22 (height 2.30)
% =========================================================================
\path[fill=rdBlueBg!65,draw=rdBlue!38,line width=.6pt,rounded corners=4pt] (0.02,-.02) rectangle (3.20,-4.42);
\node[ttl] at (.14,-.34) {(a) PSNR improvement};

\draw[rdLine!80,densely dashed,line width=.4pt] (.86,-1.22)--(3.08,-1.22) (.86,-2.37)--(3.08,-2.37);
\foreach \yy/\ll in {-3.52/0,-2.37/50,-1.22/100}{
  \node[anchor=east,text=rdMuted] at (.79,\yy) {\ll};
}
\node[rotate=90,text=rdMuted] at (.22,-2.37) {Improved edits (\%)};

\foreach \frac/\pct/\col [count=\i from 0] in {0.620/62/rdBlue!48, 0.848/85/rdBlue!68, 0.942/94/rdBlue!86, 0.951/95/rdBlueD}{
  \pgfmathsetmacro{\bx}{0.93+0.535*\i}
  \path[fill=\col,rounded corners=1.0pt] (\bx,-3.52) rectangle ++(0.455,{2.30*\frac});
  \node[bb,anchor=south,fill=rdBlueBg!65,inner ysep=.4pt,text=rdBlueD] at ({\bx+0.2275},{-3.52+2.30*\frac+0.05}) {\pct};
}
\draw[rdInk!70,line width=.6pt] (.86,-1.18)--(.86,-3.52)--(3.08,-3.52);
% Bin edges sit between the bars
\foreach \e [count=\i from 0] in {0.2,0.3,0.4}{
  \draw[rdInk!65,line width=.5pt] ({1.425+0.535*\i},-3.52)--++(0,-.06);
  \node[anchor=north] at ({1.425+0.535*\i},-3.64) {\e};
}
\node[text=rdMuted] at (1.97,-4.14) {Tool probability $p_\theta$};

% =========================================================================
% (b) Stopping margin (1,440 MiO100 images, Tab. 13)
%     x = 4.42 + eta/0.20*2.92;  PSNR: y = -3.52 + (p-20.4)/1.6*2.30;  below input: y = -3.52 + w/16*2.30
% =========================================================================
\path[fill=rdBlueBg!65,draw=rdBlue!38,line width=.6pt,rounded corners=4pt] (3.34,-.02) rectangle (8.28,-4.42);
\node[ttl] at (3.46,-.34) {(b) Stopping margin};
\fill[rdBlue] (3.54,-.78) circle (1.5pt);
\node[bb,anchor=west,text=rdBlueD] at (3.65,-.78) {PSNR (left)};
\node[rectangle,fill=rdWarm,minimum size=2.8pt] at (5.62,-.78) {};
\node[bb,anchor=west,text=rdWarm] at (5.73,-.78) {Below input (right)};

\pgfmathdeclarefunction{rdx}{1}{\pgfmathparse{4.42+(#1)*14.6}}%
\pgfmathdeclarefunction{rdp}{1}{\pgfmathparse{-3.52+((#1)-20.4)*1.4375}}%
\pgfmathdeclarefunction{rdw}{1}{\pgfmathparse{-3.52+(#1)*0.14375}}%
\path[fill=rdBlue!8] ({rdx(.03)},-1.22) rectangle ({rdx(.10)},-3.52);
\foreach \p in {20.6,21.0,21.4,21.8}{
  \draw[rdLine!70,densely dashed,line width=.38pt] (4.42,{rdp(\p)})--(7.34,{rdp(\p)});
  \node[anchor=east,text=rdBlueD] at (4.35,{rdp(\p)}) {\p};
}
\foreach \h in {0,5,10,15}{\node[anchor=west,text=rdWarm] at (7.42,{rdw(\h)}) {\h};}
\foreach \e/\l in {0/0,.05/0.05,.10/0.10,.15/0.15,.20/0.20}{
  \draw[rdInk!65,line width=.5pt] ({rdx(\e)},-3.52)--++(0,-.06);
  \node[anchor=north] at ({rdx(\e)},-3.64) {\l};
}
\draw[rdBlue!55,densely dashed,line width=.55pt] ({rdx(.07)},-1.52)--({rdx(.07)},-3.52);
\draw[rdBlueD!80,line width=.65pt] (4.42,-1.22)--(4.42,-3.52);
\draw[rdInk!70,line width=.6pt] (4.42,-3.52)--(7.34,-3.52);
\draw[rdWarm!80,line width=.65pt] (7.34,-1.22)--(7.34,-3.52);
\node[bb,rotate=90,text=rdBlueD] at (3.55,-2.37) {PSNR$\uparrow$ (dB)};
\node[bb,rotate=-90,text=rdWarm] at (8.04,-2.37) {Below input$\downarrow$ (\%)};
\node[text=rdMuted] at (5.88,-4.14) {Stopping margin $\eta$};

\draw[rdBlue,line width=1.25pt] plot coordinates {
  ({rdx(0)},{rdp(21.42)}) ({rdx(.01)},{rdp(21.46)}) ({rdx(.03)},{rdp(21.51)}) ({rdx(.05)},{rdp(21.53)})
  ({rdx(.07)},{rdp(21.57)}) ({rdx(.10)},{rdp(21.51)}) ({rdx(.15)},{rdp(21.25)}) ({rdx(.20)},{rdp(20.58)})};
\draw[rdWarm,densely dashed,line width=1.1pt] plot coordinates {
  ({rdx(0)},{rdw(12.8)}) ({rdx(.01)},{rdw(12.2)}) ({rdx(.03)},{rdw(11.4)}) ({rdx(.05)},{rdw(9.7)})
  ({rdx(.07)},{rdw(7.6)}) ({rdx(.10)},{rdw(5.9)}) ({rdx(.15)},{rdw(4.0)}) ({rdx(.20)},{rdw(2.6)})};
\foreach \e/\p/\w in {0/21.42/12.8,.01/21.46/12.2,.03/21.51/11.4,.05/21.53/9.7,.07/21.57/7.6,.10/21.51/5.9,.15/21.25/4.0,.20/20.58/2.6}{
  \fill[rdBlue,draw=white,line width=.4pt] ({rdx(\e)},{rdp(\p)}) circle (1.5pt);
  \node[rectangle,fill=rdWarm,draw=white,line width=.4pt,minimum size=2.8pt] at ({rdx(\e)},{rdw(\w)}) {};
}
% Peak at eta = 0.07
\fill[rdBlueD,draw=white,line width=.7pt] ({rdx(.07)},{rdp(21.57)}) circle (2.2pt);
\node[rectangle,fill=rdWarm,draw=white,line width=.7pt,minimum size=4.1pt] at ({rdx(.07)},{rdw(7.6)}) {};
\node[bb,anchor=south,fill=white,draw=rdBlue!45,line width=.4pt,rounded corners=1.8pt,inner xsep=2.5pt,inner ysep=1.5pt,text=rdBlueD] at (6.12,-1.56) {$\eta{=}0.07$: 21.57\,dB};
\node[anchor=west,fill=white,draw=rdWarm!35,line width=.4pt,rounded corners=1.5pt,inner xsep=1.8pt,inner ysep=1.2pt,text=rdWarm] at (4.50,-3.27) {\textbf{7.6\%} (from 12.8\%)};
\draw[rdWarm!70,line width=.45pt] (5.18,-3.11)--(5.40,-2.53);
\end{tikzpicture}%
\endgroup%
}
\caption{\textbf{Action probabilities in fidelity mode on MiO100.}
\textbf{(a)}~Fraction of edits that improve PSNR, grouped by the selected tool's probability.
\textbf{(b)}~We replay 1,440 trajectories at different stopping margins. Circles show mean PSNR and squares show the fraction of outputs below input PSNR. The default margin is zero (\cref{sec:supp_gate_sens,tab:supp_gate}).}
\label{fig:readout}
\end{figure}
\paragraph{Grouped training targets.}
Grouping limits bias toward larger categories (\cref{fig:data}b, \cref{eq:label}). With multi-step supervision, grouping improves fidelity PSNR over flat targets in joint training (21.42 vs.\ 21.06\,dB) and fidelity-only training (21.48 vs.\ 21.15\,dB, \cref{tab:supp_abl}a).

\paragraph{Action probabilities and stopping.}
Selected tools with higher probabilities improve PSNR more often. In fidelity mode, 62\% of selected tools with probability below $0.2$ improve PSNR, compared with 95\% at or above $0.4$ (\cref{fig:readout}a). All main comparisons use the default argmax rule (\cref{eq:infer}). To assess stopping sensitivity on MiO100, we replay fidelity trajectories with different margins. At $\eta=0.07$, mean RGB PSNR rises from 21.42 to 21.57\,dB and the share of outputs below input PSNR falls from 12.8\% to 7.6\% (\cref{fig:readout}b, \cref{sec:supp_gate_sens}).

\section{Conclusion}
\label{sec:conclusion}

\ours reformulates agentic image restoration as a sequence of goal-conditioned decisions under Jev's System One paradigm.
Offline search provides supervision for each decision by tracing how the choice of a tool affects later restoration.
On MiO100, the model trained with grouped multi-step targets achieves higher PSNR and lower LPIPS than its single-step counterpart under all three goals.
Changing the goal alone alters which tools run, in what order, and when restoration stops. The model makes each decision in one forward pass and executes only the selected tool.

\paragraph{Limitations and future work.}
Our training procedure requires paired images and explores a finite set of sequences on synthetic degradations. Adding tools to the current set of 23 requires evaluating their interactions with existing tools.
In the stopping sensitivity analysis, fidelity mode at $\eta=0.07$ falls 0.57\,dB short of oracle stopping on average (\cref{sec:supp_gate_sens}). Future work could incorporate realistic degradation synthesis~\cite{chen2025genhaze} to narrow the gap to real-world inputs, and condition stopping decisions on edit history.
\par

\clearpage
{
    \small\linespread{0.98}\selectfont
    \setlength{\bibsep}{0pt plus .1pt}
    \bibliographystyle{ieeenat_fullname}
    \bibliography{main}
}

\appendix
\clearpage
\renewcommand{\topfraction}{0.90}
\renewcommand{\dbltopfraction}{0.90}
\renewcommand{\textfraction}{0.08}
\renewcommand{\dblfloatpagefraction}{0.65}
\setcounter{dbltopnumber}{3}
\setlength{\dblfloatsep}{10pt plus 2pt minus 2pt}
\setlength{\dbltextfloatsep}{12pt plus 2pt minus 2pt}
\setlength{\intextsep}{8pt plus 2pt minus 2pt}
\twocolumn[
  \centering
  \Large
  \textbf{\thetitle}\\
  \vspace{0.5em}Appendix \\
  \vspace{1.0em}
]

\section{Offline Search and Training Targets}
\label{sec:supp_data}

\paragraph{Search trees.}
We use about 10,000 LSDIR~\cite{li2023lsdir} training images disjoint from MiO100. We combine up to four degradations from AgenticIR's eight families, including the combinations used in MiO100. We center motion blur kernels and estimate missing depth maps for haze with Depth Anything V2~\cite{yang2024depthanythingv2}. Clean inputs teach immediate stopping.

For each input, all three goals share a search tree with at most six edits per path. We evaluate all 23 tools at each labeled node and extend distinct, improving branches. The valid tool set $\mathcal V(n)$ starts with all tools. Once a path uses OSEDiff, PiSA-SR, or Real-HAT-GAN, a further use of any of these three is valid only if neither LPIPS nor DISTS increases. Every task thus retains at least one tool.

\paragraph{Goal scores.}
We use the same normalization in \cref{eq:goal} for all three goals. We estimate $(\mu_k,\sigma_k)$ on the offline search pool, obtaining $(18.61,4.68)$ for PSNR, $(0.542,0.178)$ for SSIM, $(2.57,0.79)$ for Q-Align, $(43.98,14.90)$ for UniPercept, $(0.539,0.204)$ for LPIPS, and $(0.297,0.092)$ for DISTS.

\paragraph{Backing up gains.}
For each goal, we traverse the tree from leaves to root. Let $\val_g(n)$ denote the best score attainable from $n$ after deducting $c=0.01$ per edit. At a leaf, $\val_g(n)=\score_g(x_n)$. For a tool $a$ leading to child $n_a$, we compute
\begin{align}
Q_g(n,a)&=\val_g(n_a)-c, \label{eq:qval}\\
\val_g(n)&=\max\Big\{\score_g(x_n),\max_{a\in\mathcal V(n)}Q_g(n,a)\Big\}.
\label{eq:value}
\end{align}
With $R_g(n)=\val_g(n)-\score_g(x_n)$, the gain separates into two contributions minus the edit cost,
\[
\begin{aligned}
\gain_g(n,a)&=Q_g(n,a)-\score_g(x_n)\\
&=\underbrace{\score_g(x_{n_a})-\score_g(x_n)}_{\text{immediate improvement}}+
\underbrace{R_g(n_a)}_{\text{later gain}}-c.
\end{aligned}
\]
A sixth edit reaches a leaf $n_a$, so $R_g(n_a)=0$ and the gain reduces to the immediate improvement minus $c$. The term $\score_g(x_n)$ in \cref{eq:value} lets a sequence end at $n$. The local \STOP gain $\delta_g$ is $0.05$, $0.08$, or $0.15$ for fidelity, balanced, or perceptual supervision, respectively. It affects the target at $n$ without truncating $R_g(n)$.

\paragraph{Partially expanded nodes.}
We evaluate the immediate output of every valid tool at $n$. For tools in $E$, we explore further edits from that output. For the remaining tools $N=\mathcal V(n)\setminus E$, the immediate gain may underestimate the value of the branch. When both sets are nonempty, we omit the node--goal pair from the loss if
\begin{equation}
\max_{a \in N} \gain_g(n, a) > \max\Big\{\delta_g,\ \max_{a \in E} \gain_g(n, a)\Big\} - 0.1.
\label{eq:filter}
\end{equation}
The node still informs ancestor values (\cref{fig:supp_targets}).

\paragraph{Grouped targets.}
With a flat softmax, $m$ tools that each trail one alternative by $\Delta$ jointly outweigh it when $m e^{-\Delta/\tau}>1$. We instead score each group by its best valid action. Let $\mathcal V_P=P\cap(\mathcal V(n)\cup\{\STOP\})$ and $M_P=\max_{a\in\mathcal V_P}\gain_g(n,a)$. For $a\in\mathcal V_P$, the reference implementation uses $\tau=0.03$ to compute the two factors in \cref{eq:label}
\[
q_P=\frac{e^{M_P/\tau}}{\sum_{P'\in\mathcal P} e^{M_{P'}/\tau}},
\quad
r(a\mid P)=\frac{e^{\gain_g(n,a)/\tau}}{\sum_{b\in\mathcal V_P} e^{\gain_g(n,b)/\tau}}.
\]
It sets $r(a\mid P)=0$ for $a\in P\setminus\mathcal V_P$.
When training and calibrating the reported model, we stored within-group comparisons only for $q_P\geq 0.05$ and used $r(a\mid P)=1/|P|$ over the full group whenever a comparison was missing.

\input{fig/targets_supp}

\paragraph{How lookahead changes supervision.}
\Cref{tab:supp_data} summarizes the targets on retained states. Of the 8,950 first-action reversals in \cref{tab:supp_reversal}, 78.8\% change the restoration task.

\begin{table}[t]
\centering
\caption{\textbf{Soft targets on retained training states.} The last row gives the share of near one-hot targets.}
\label{tab:supp_data}
\footnotesize
\begin{tabular*}{\columnwidth}{@{\extracolsep{\fill}}lrrr@{}}
\toprule
 & Fidelity & Balanced & Perceptual \\
\midrule
\STOP ranks first & 24.2\% & 23.6\% & 25.2\% \\
Mean $p^\star(\STOP)$ & 0.157 & 0.185 & 0.233 \\
$\max_a p^\star(a\mid n,g)>0.9$ & 34.9\% & 44.0\% & 62.0\% \\
\bottomrule
\end{tabular*}
\end{table}

\begin{table*}[t]
\centering
\caption{\textbf{When does lookahead change the first action?} A reversal occurs when immediate and multi-step gains rank different actions first at a retained root. $\Delta G_g$ is the mean advantage of the multi-step choice on reversed pairs, measured by \cref{eq:gain}. The right panel groups inputs by the number of degradations $k$.}
\label{tab:supp_reversal}
\footnotesize
\begin{minipage}[t]{0.493\textwidth}
\centering
\begin{tabular*}{\linewidth}{@{\extracolsep{\fill}}lrrrr@{}}
\toprule
Goal & Pairs & Reversals & Rate & $\Delta G_g$ \\
\midrule
Fidelity & 7,157 & 2,205 & 30.8\% & $+0.240$ \\
Balanced & 7,370 & 3,329 & 45.2\% & $+0.258$ \\
Perceptual & 7,270 & 3,416 & 47.0\% & $+0.280$ \\
\midrule
\textbf{All} & \textbf{21,797} & \textbf{8,950} & \textbf{41.1\%} & $\mathbf{+0.262}$ \\
\bottomrule
\end{tabular*}
\end{minipage}\hfill
\begin{minipage}[t]{0.477\textwidth}
\centering
\setlength{\tabcolsep}{3pt}
\begin{tabular*}{\linewidth}{@{\extracolsep{\fill}}rrrrrr@{}}
\toprule
$k$ & Pairs & Fidelity & Balanced & Perceptual & All \\
\midrule
0 & 1,077 & 0.0\% & 0.0\% & 0.0\% & 0.0\% \\
1 & 976 & 12.4\% & 24.0\% & 36.0\% & 22.8\% \\
2 & 13,548 & 38.1\% & 47.9\% & 51.1\% & 45.8\% \\
3 & 5,050 & 26.4\% & 54.0\% & 49.6\% & 43.4\% \\
4 & 1,146 & 14.4\% & 33.9\% & 38.2\% & 28.5\% \\
\bottomrule
\end{tabular*}
\end{minipage}
\end{table*}

\section{Training the Single-Pass Policy}
\label{sec:supp_train}

\paragraph{Inputs.}
The prompt specifies the goal and asks for the next action on the current image (\cref{tab:supp_prompt}). We give each of the 23 tools and \STOP its own option. We shuffle options and their targets together during training and fix the order at inference.

\begin{table}[t]
\centering
\caption{\textbf{Prompt template.} The current image, goal and question precede a flat list of options. Each tool name includes its task, e.g., ``denoising (X-Restormer)''. \STOP is a separate option.}
\label{tab:supp_prompt}
\footnotesize
\setlength{\tabcolsep}{3pt}
\begin{tabular*}{\columnwidth}{@{\extracolsep{\fill}}l l@{}}
\toprule
Goal & Phrase \\
\midrule
Fidelity & stay faithful to the true content \\
Balanced & faithful to the true content and good-looking \\
Perceptual quality & best-looking result \\
\midrule
\multicolumn{2}{@{}l}{Which action should be applied to the current image next?} \\
\bottomrule
\end{tabular*}
\end{table}

\paragraph{Action probabilities.}
For action $a$ in slot $j(a)$, we add a learned bias to the logit of option token $v_{j(a)}$ at the final input position,
\[
z_\theta(a;x,g)=\ell_{v_{j(a)}}(x,g)+b_{j(a)}.
\]
Writing the temperature $T$ explicitly, the distribution $p_\theta$ in \cref{eq:infer,eq:loss} is a single softmax over all 24 actions,
\begin{equation}
p_{\theta,T}(a\mid x,g)=
\frac{\exp(z_\theta(a;x,g)/T)}
{\sum_{a'\in\mathcal A}\exp(z_\theta(a';x,g)/T)} .
\label{eq:model}
\end{equation}
We train one LoRA adapter and the slot biases for all goals at $T=1$ (\cref{tab:supp_train}). We then fit a shared $T$ by minimizing mean squared error against soft targets on 1,293 held-out LSDIR state--goal pairs. The fitted $T=1.829$ rescales probability margins while preserving the default argmax.

\begin{table}[t]
\centering
\caption{\textbf{Training configuration.} One model serves all three goals.}
\label{tab:supp_train}
\footnotesize
\setlength{\tabcolsep}{4pt}
\resizebox{\columnwidth}{!}{%
\begin{tabular}{@{}l l@{}}
\toprule
Base model & Qwen3.5-9B \\
LoRA & rank 256, $\alpha = 512$, dropout 0.05, all linear layers \\
Trainable parameters & 820M \\
Optimizer & AdamW, $\beta = (0.9, 0.95)$, weight decay 0.1 \\
Learning rate & $2.5\times10^{-5}$, cosine, 3\% warm-up \\
Gradient clipping & 1.0 \\
Batch size & 16 \\
Steps & 6,000 \\
Precision & bfloat16 \\
\bottomrule
\end{tabular}%
}
\end{table}

\section{Evaluation Protocol}
\label{sec:supp_protocol}

\paragraph{Data and tools.}
We evaluate quality and ablations on 1,440 MiO100 images (640 in A, 400 each in B and C). The 20 frozen models use 4KAgent weights, including indoor DehazeFormer and the sharper Real-HAT-GAN variant. The remaining tools are gamma correction ($I^{1/1.5}$ on $[0,1]$), a $+40$ shift on $[0,255]$, and CLAHE. Super-resolution tools operate at the target size after bicubic upsampling.

\paragraph{Metrics.}
We match both conventions used by the published baselines in \cref{tab:mio100_main}. For \ours, we use the AgenticIR scorer with pyiqa~\cite{chen2022pyiqa} defaults for RGB PSNR and YIQ SSIM, and scikit-image for PSNR and SSIM on the BT.601 luminance channel.

\section{Inference Cost}
\label{sec:supp_timing}

\begin{table*}[t]
\centering
\caption{\textbf{Calls and latency on the 48 images in \cref{tab:speed}.} DepictQA lists evaluations / comparisons. Waste is the share of discarded tool outputs. Preloaded 4KAgent uses its full toolbox (55) or the \ours toolbox (23).}
\label{tab:supp_timing}
\footnotesize
\setlength{\tabcolsep}{3pt}
\begin{tabular*}{\textwidth}{@{\extracolsep{\fill}}ll ccccc r rrr@{}}
\toprule
 & & \multicolumn{5}{c}{Calls per image} & & \multicolumn{3}{c}{Time per image (s)$\downarrow$} \\
\cmidrule(lr){3-7}\cmidrule(l){9-11}
Agent & Setting & API & DepictQA & Qwen-VL & Jev & IQA+HPSv2 & Waste & Mean & Median & p95 \\
\midrule
AgenticIR & default & 0.81 & 11.29 / 0.88 & 0 & 0 & 0 & 54.9\% & 604.2 & 438.8 & 1,203.0 \\
 & preloaded & 0.83 & 11.67 / 0.92 & 0 & 0 & 0 & 58.5\% & 30.96 & 27.30 & 62.27 \\
\midrule
4KAgent & default & 0.79 & 7.00 / 0 & 1.00 & 0 & 56.7 & 81.6\% & 2,111.7 & 2,254.1 & 3,331.5 \\
 & preloaded (55) & 0.79 & 7.00 / 0 & 1.00 & 0 & 56.7 & 81.6\% & 123.45 & 109.56 & 237.70 \\
 & preloaded (23) & 0.85 & 7.00 / 0 & 1.00 & 0 & 31.1 & 64.2\% & 66.06 & 57.86 & 222.22 \\
\midrule
\textbf{\ours} & fidelity & 0 & 0 / 0 & 0 & 3.27 & 0 & 0\% & 2.93 & 2.48 & 6.61 \\
 & balanced & 0 & 0 / 0 & 0 & 2.75 & 0 & 0\% & 2.06 & 1.81 & 5.01 \\
 & perceptual & 0 & 0 / 0 & 0 & 2.54 & 0 & 0\% & \textbf{1.67} & \textbf{1.51} & \textbf{2.88} \\
\bottomrule
\end{tabular*}
\end{table*}

\input{fig/trace_supp}

\paragraph{Timing protocol.}
We time AgenticIR, 4KAgent (\texttt{GenMIR\_P}), and all three \ours modes on the same 48 MiO100 images, three per degradation combination. We process one image at a time on one H200 and exclude warm-up. Both baselines use \texttt{gpt-5.6-sol}~\cite{openai2026deprecations} for planning. Times include API round trips with either per-call loading or preloaded models (\cref{tab:speed,tab:supp_timing}).

\paragraph{Same 23 tools.}
Restricting preloaded 4KAgent to our toolbox cuts calls from 10.54 to 5.42 per image, with 1.94 edits retained in both settings. IQA and HPSv2 scoring still takes 25.08\,s per image. We score the outputs of the recorded tool sequences with the AgenticIR scorer. On these 48 images, balanced \ours achieves higher RGB PSNR (21.63 vs.\ 21.19\,dB), lower LPIPS (0.239 vs.\ 0.276), and higher MUSIQ (73.45 vs.\ 68.21) than 4KAgent.

\section{Goal-Conditioned Decisions and Ablations}
\label{sec:supp_results}

\subsection{Tool Choice and Order}
The next action depends on the current image (\cref{fig:supp_trace}) and goal (\cref{fig:supp_qual}). All three goals yield distinct sequences on 33.9\% of images. The policy selects \STOP on over 97\% of images under each goal, while the use of diffusion varies sharply with the goal (\cref{tab:supp_traj}).

\begin{table}[!htb]
\centering
\caption{\textbf{Goal-conditioned behavior on MiO100.} Each column reports a percentage of the 1,440 images.}
\label{tab:supp_traj}
\footnotesize
\setlength{\tabcolsep}{3pt}
\begin{tabular*}{\columnwidth}{@{\extracolsep{\fill}}lrr@{}}
\toprule
Goal & \STOP selected & Diffusion used \\
\midrule
Fidelity   & 97.4\% & 0.0\% \\
Balanced   & 99.7\% & 68.5\% \\
Perceptual & 99.9\% & 81.2\% \\
\bottomrule
\end{tabular*}
\end{table}

\subsection{Sensitivity to the Stopping Margin}
\label{sec:supp_gate_sens}
We replay all 1,440 fidelity trajectories and stop when the best tool leads \STOP by less than $\eta>0$,
\[
\max_{a\in\mathcal T}p_{\theta,T}(a\mid x_t,g)-p_{\theta,T}(\STOP\mid x_t,g)<\eta .
\]
The default argmax ($\eta=0$) favors \STOP on ties. For this sensitivity analysis, we hold out each MiO100 degradation group in turn and maximize mean RGB PSNR on the other two. All three splits select $\eta=0.07$ (\cref{tab:supp_gate}).

\begin{table}[!htb]
\centering
\caption{\textbf{Stopping margin and RGB PSNR (dB).} The oracle picks the best prefix per image, including the input.}
\label{tab:supp_gate}
\footnotesize
\setlength{\tabcolsep}{3.5pt}
\resizebox{\columnwidth}{!}{%
\begin{tabular}{@{}lccccc@{}}
\toprule
$\eta$ & A$\uparrow$ & B$\uparrow$ & C$\uparrow$ & All$\uparrow$ & Below input (\%)$\downarrow$ \\
\midrule
0 (default) & 21.89 & 22.13 & 19.94 & 21.42 & 12.8 \\
0.01 & 21.92 & 22.15 & 20.04 & 21.46 & 12.2 \\
0.03 & 21.96 & 22.22 & \textbf{20.07} & 21.51 & 11.4 \\
0.05 & 22.02 & 22.24 & 20.03 & 21.53 & 9.7 \\
\textbf{0.07 (peak)} & \textbf{22.05} & 22.37 & 20.02 & \textbf{21.57} & 7.6 \\
0.10 & 22.01 & \textbf{22.40} & 19.82 & 21.51 & 5.9 \\
0.15 & 21.87 & 22.10 & 19.42 & 21.25 & 4.0 \\
0.20 & 21.06 & 21.37 & 19.01 & 20.58 & 2.6 \\
\midrule
\textit{Oracle upper bound} & \textit{22.57} & \textit{23.09} & \textit{20.50} & \textit{22.14} & \textit{0.0} \\
\bottomrule
\end{tabular}%
}
\end{table}

\begin{figure*}[tp]
\centering
\setlength{\tabcolsep}{1.2pt}
\renewcommand{\arraystretch}{0.88}
\newcommand{\qp}[1]{\parbox[t]{0.136\textwidth}{\centering\fontsize{6.2}{7.2}\selectfont\textcolor{black!78}{#1}}}
\resizebox{\textwidth}{!}{%
\begin{tabular}{@{}ccccccc@{}}
\footnotesize Input & \footnotesize AgenticIR & \footnotesize 4KAgent & \footnotesize \textbf{Ours} (fidelity) & \footnotesize \textbf{Ours} (balanced) & \footnotesize \textbf{Ours} (perceptual) & \footnotesize Ground truth \\[2pt]
\includegraphics[width=0.1385\textwidth]{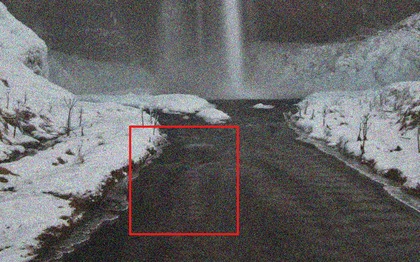} & \includegraphics[width=0.1385\textwidth]{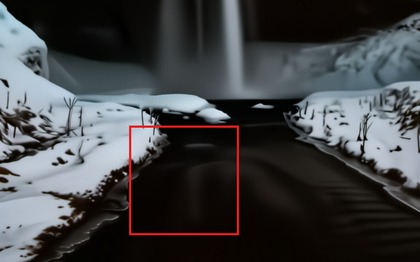} & \includegraphics[width=0.1385\textwidth]{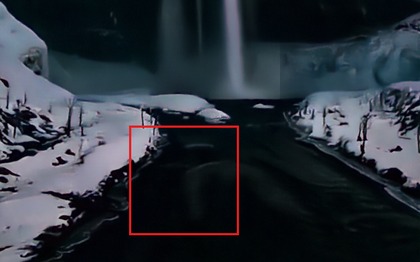} & \includegraphics[width=0.1385\textwidth]{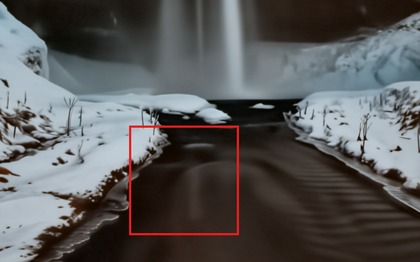} & \includegraphics[width=0.1385\textwidth]{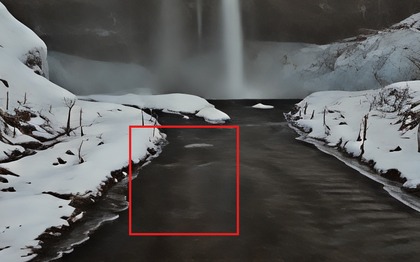} & \includegraphics[width=0.1385\textwidth]{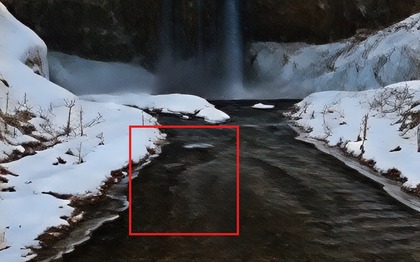} & \includegraphics[width=0.1385\textwidth]{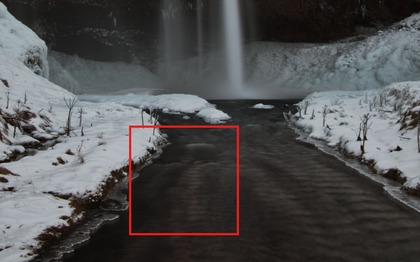} \\
\includegraphics[width=0.1385\textwidth]{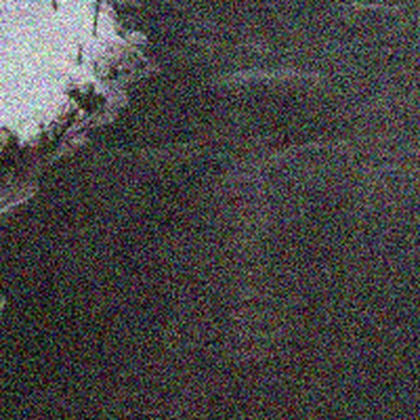} & \includegraphics[width=0.1385\textwidth]{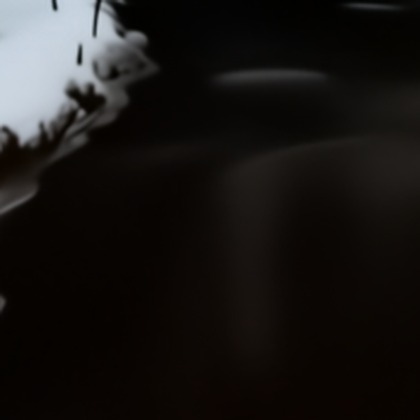} & \includegraphics[width=0.1385\textwidth]{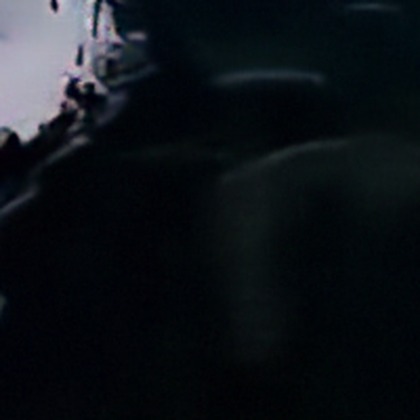} & \includegraphics[width=0.1385\textwidth]{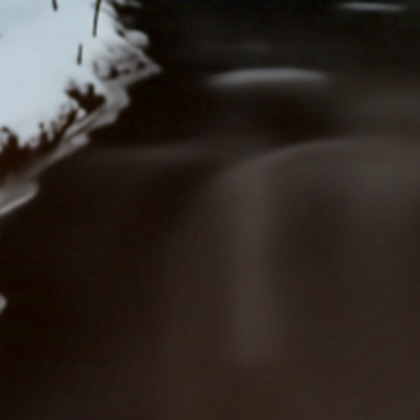} & \includegraphics[width=0.1385\textwidth]{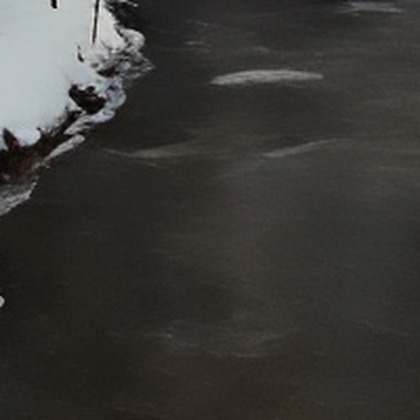} & \includegraphics[width=0.1385\textwidth]{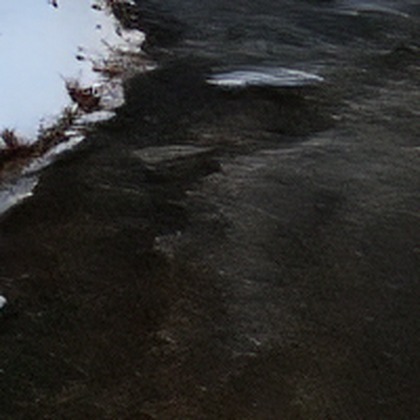} & \includegraphics[width=0.1385\textwidth]{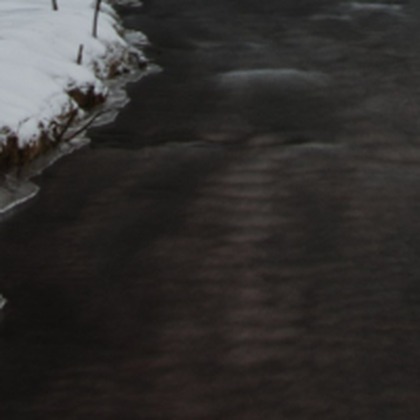} \\
\scriptsize 15.14\,dB & \scriptsize 21.43\,dB & \scriptsize 18.31\,dB & \scriptsize \textbf{22.08\,dB} & \scriptsize 19.84\,dB & \scriptsize 18.33\,dB & \scriptsize -- \\
 & \qp{SwinIR $\to$ X-Rest.} & \qp{MAXIM $\to$ X-Rest.} & \qp{X-Rest. $\to$ DehazeF.\\$\to$ Gamma} & \qp{RIDCP $\to$ OSEDiff} & \qp{OSEDiff $\to$ RIDCP} & \\[11pt]
\includegraphics[width=0.1385\textwidth]{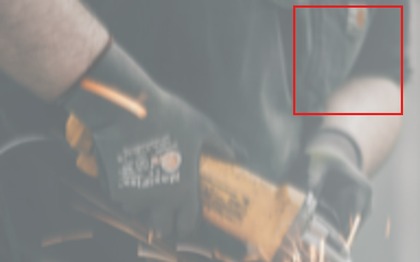} & \includegraphics[width=0.1385\textwidth]{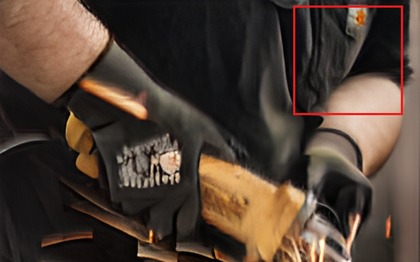} & \includegraphics[width=0.1385\textwidth]{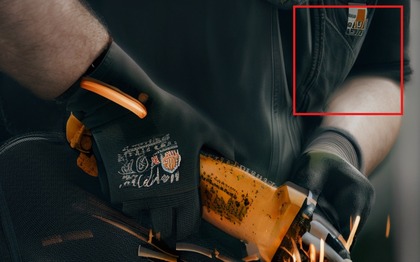} & \includegraphics[width=0.1385\textwidth]{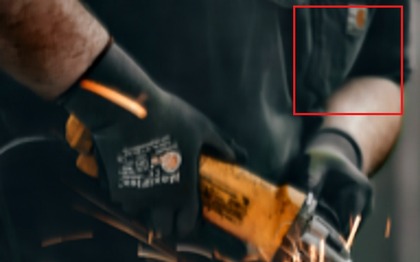} & \includegraphics[width=0.1385\textwidth]{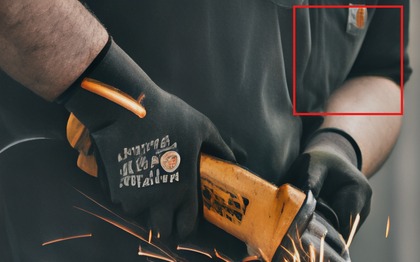} & \includegraphics[width=0.1385\textwidth]{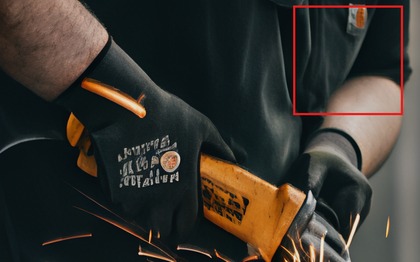} & \includegraphics[width=0.1385\textwidth]{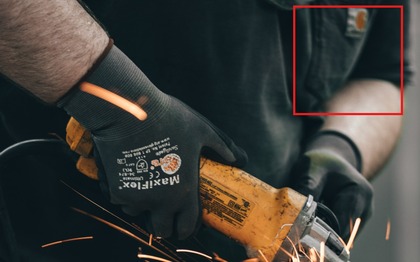} \\
\includegraphics[width=0.1385\textwidth]{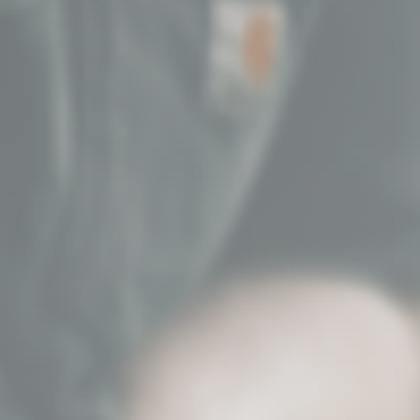} & \includegraphics[width=0.1385\textwidth]{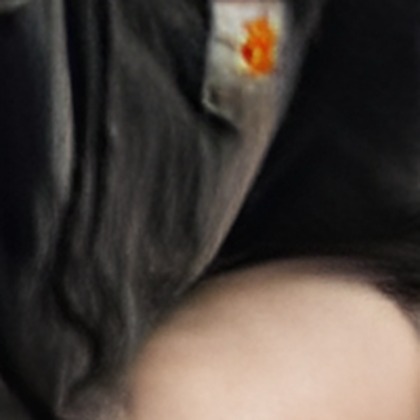} & \includegraphics[width=0.1385\textwidth]{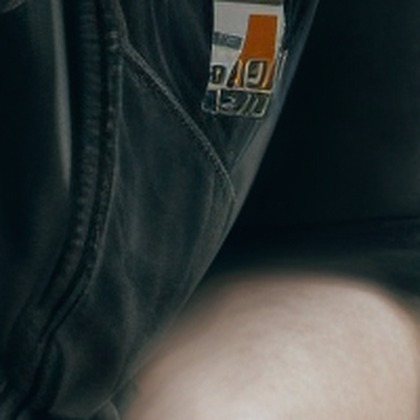} & \includegraphics[width=0.1385\textwidth]{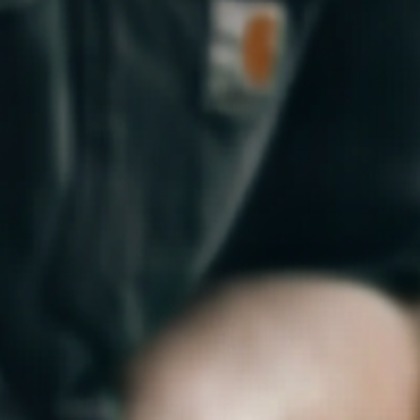} & \includegraphics[width=0.1385\textwidth]{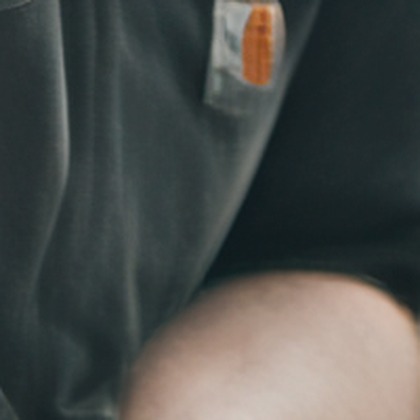} & \includegraphics[width=0.1385\textwidth]{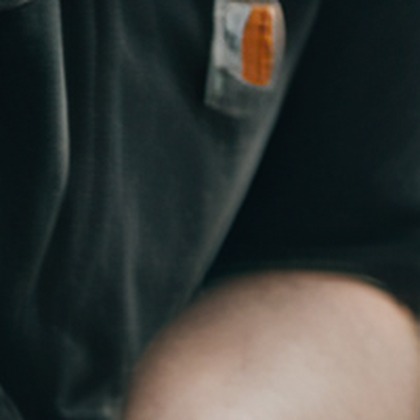} & \includegraphics[width=0.1385\textwidth]{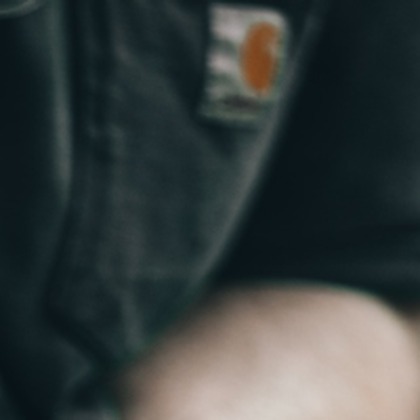} \\
\scriptsize 9.63\,dB$^\ast$ & \scriptsize 17.72\,dB & \scriptsize 17.24\,dB & \scriptsize \textbf{18.49\,dB} & \scriptsize 16.56\,dB & \scriptsize 17.31\,dB & \scriptsize -- \\
 & \qp{RIDCP\\$\to$ SwinIR (Real-ISR)} & \qp{DehazeF. $\to$ DiffBIR} & \qp{DehazeF. $\to$ X-Rest.\\$\to$ Rest.} & \qp{DehazeF. $\to$ OSEDiff} & \qp{X-Rest. $\to$ OSEDiff} & \\
\end{tabular}%
}
\caption{\textbf{How the goal changes tool selection.} Balanced and perceptual modes reverse the order of RIDCP and OSEDiff (top) or choose different tools before OSEDiff (bottom). Arrows show retained edits. Values give RGB PSNR. Rest.\ = Restormer, X-Rest.\ = X-Restormer, DehazeF.\ = DehazeFormer. $^\ast$Bicubic upsampling.}
\label{fig:supp_qual}
\end{figure*}

\subsection{Supervision and Grouping}
Grouping improves fidelity PSNR and SSIM under both joint and fidelity-only training (\cref{tab:supp_abl}a). In fidelity-only training, flat targets yield higher scores on all three no-reference metrics (\cref{tab:supp_abl}b).

\begin{table*}[tp]
\centering
\caption{\textbf{Supervision and grouping on all 1,440 MiO100 images.} (a) RGB PSNR (dB), YIQ SSIM, and LPIPS. (b) Mean changes in no-reference scores from the first setting to the second in a separate paired evaluation on the same images. Positive values indicate improvement.}
\label{tab:supp_abl}
\footnotesize
\setlength{\tabcolsep}{3pt}
% Paired no-reference means (MANIQA / CLIP-IQA / MUSIQ), reference -> grouped multi-step.
% Joint, fidelity: 0.2954 / 0.4201 / 52.6989 -> 0.2921 / 0.4162 / 53.1418
% Joint, balanced: 0.4364 / 0.6546 / 69.5794 -> 0.4383 / 0.6572 / 69.4535
% Joint, perceptual: 0.4505 / 0.6788 / 70.1263 -> 0.4480 / 0.6786 / 69.8741
% Fidelity only: 0.2998 / 0.4229 / 54.5220 -> 0.2964 / 0.4210 / 53.8872
\begin{tabular*}{\textwidth}{@{\extracolsep{\fill}}llllcccccc@{}}
\toprule
\multicolumn{4}{@{}l}{\textbf{(a) Full-reference scores}} & \multicolumn{3}{c}{PSNR$\uparrow$ by group} & \multicolumn{3}{c}{All images} \\
\cmidrule(lr){5-7}\cmidrule(l){8-10}
Training & Goal & Supervision & Targets & A & B & C & PSNR$\uparrow$ & SSIM$\uparrow$ & LPIPS$\downarrow$ \\
\midrule
Joint & Fidelity & Immediate & Grouped & 21.46 & 21.65 & 19.33 & 20.92 & 0.667 & 0.351 \\
 &  & Multi-step & Flat & 21.56 & 21.78 & 19.52 & 21.06 & 0.676 & \textbf{0.340} \\
 &  & Multi-step & Grouped & \textbf{21.89} & \textbf{22.13} & \textbf{19.94} & \textbf{21.42} & \textbf{0.681} & 0.344 \\
\addlinespace[2pt]
 & Balanced & Immediate & Grouped & 20.01 & 20.46 & 17.69 & 19.49 & 0.603 & 0.270 \\
 &  & Multi-step & Grouped & \textbf{20.57} & \textbf{20.91} & \textbf{18.26} & \textbf{20.02} & \textbf{0.616} & \textbf{0.262} \\
\addlinespace[2pt]
 & Perceptual & Immediate & Grouped & 19.14 & 19.23 & 17.36 & 18.67 & 0.570 & 0.283 \\
 &  & Multi-step & Grouped & \textbf{19.61} & \textbf{19.80} & \textbf{17.90} & \textbf{19.19} & \textbf{0.586} & \textbf{0.274} \\
\midrule
Fidelity only & Fidelity & Multi-step & Flat & 21.65 & 21.67 & 19.83 & 21.15 & 0.682 & 0.340 \\
 &  & Multi-step & Grouped & \textbf{22.00} & \textbf{21.95} & \textbf{20.17} & \textbf{21.48} & \textbf{0.688} & \textbf{0.337} \\
\bottomrule
\end{tabular*}
\par\smallskip
\begin{tabular*}{\textwidth}{@{\extracolsep{\fill}}lllrrr@{}}
\multicolumn{6}{@{}l}{\textbf{(b) Paired changes in no-reference scores}} \\
\midrule
Training & Goal & Comparison & $\Delta$MANIQA & $\Delta$CLIP-IQA & $\Delta$MUSIQ \\
\midrule
Joint & Fidelity & Immediate $\to$ multi-step (grouped) & $-0.0033$ & $-0.0039$ & $+0.44$ \\
 & Balanced & Immediate $\to$ multi-step (grouped) & $+0.0019$ & $+0.0026$ & $-0.13$ \\
 & Perceptual & Immediate $\to$ multi-step (grouped) & $-0.0025$ & $-0.0002$ & $-0.25$ \\
\midrule
Fidelity only & Fidelity & Flat $\to$ grouped (multi-step) & $-0.0034$ & $-0.0019$ & $-0.63$ \\
\bottomrule
\end{tabular*}
\end{table*}

\section{LLM Usage Statement}
\label{sec:llm}
Large language models assisted with grammar checking, phrasing refinement, and readability during manuscript preparation. All edits were reviewed by the authors, who take full responsibility for the manuscript and results.

\end{document}